\documentclass[10pt,letterpaper,twocolumn]{article}
\usepackage[top=.83in,bottom=.86in,left=.72in,right=.72in,columnsep=.29in]{geometry}
\usepackage{times,graphicx,natbib,caption,algorithm,algorithmic,amsmath,amssymb,booktabs,multirow,xcolor,url}
\definecolor{ink}{HTML}{183B4C}
\definecolor{accent}{HTML}{166B71}
\usepackage[colorlinks=true,linkcolor=accent,citecolor=accent,urlcolor=accent]{hyperref}
\newtheorem{assumption}{Assumption}
\newtheorem{lemma}{Lemma}
\newtheorem{proposition}{Proposition}
\newtheorem{corollary}{Corollary}
\newtheorem{remark}{Remark}
\newenvironment{proof}[1][Proof]{\par\noindent\textit{#1.}\ }{\hfill$\square$\par\medskip}
\makeatletter
\def\@opargbegintheorem#1#2#3{\trivlist
      \item[\hskip \labelsep{\bfseries #1\ #2}]{\bfseries (#3)}\ \itshape\ignorespaces}
\makeatother

\begin{document}
\twocolumn[{\begin{@twocolumnfalse}
\begin{center}
{\fontsize{17}{20}\selectfont\bfseries CHORD: Rollout-Free Off-Policy Replay of the Denoising Chain\\
for Sample-Efficient Diffusion-Policy Reinforcement Learning\par}
\vspace{12pt}
{\large Kuanyen Liu$^{1}$\quad Ren-jyun Huang$^{2}$\quad Chong-Yan Chen$^{1}$\quad Ning-Han Liu$^{3}$\par}
\vspace{5pt}
{\small $^{1}$University of Illinois Urbana-Champaign\quad $^{2}$National Yang Ming Chiao Tung University\\
$^{3}$National Pingtung University of Science and Technology\par}
\vspace{4pt}

\vspace{12pt}
\begin{minipage}{\textwidth}
\centering
\includegraphics[width=0.98\textwidth,trim=0 65 0 10,clip]{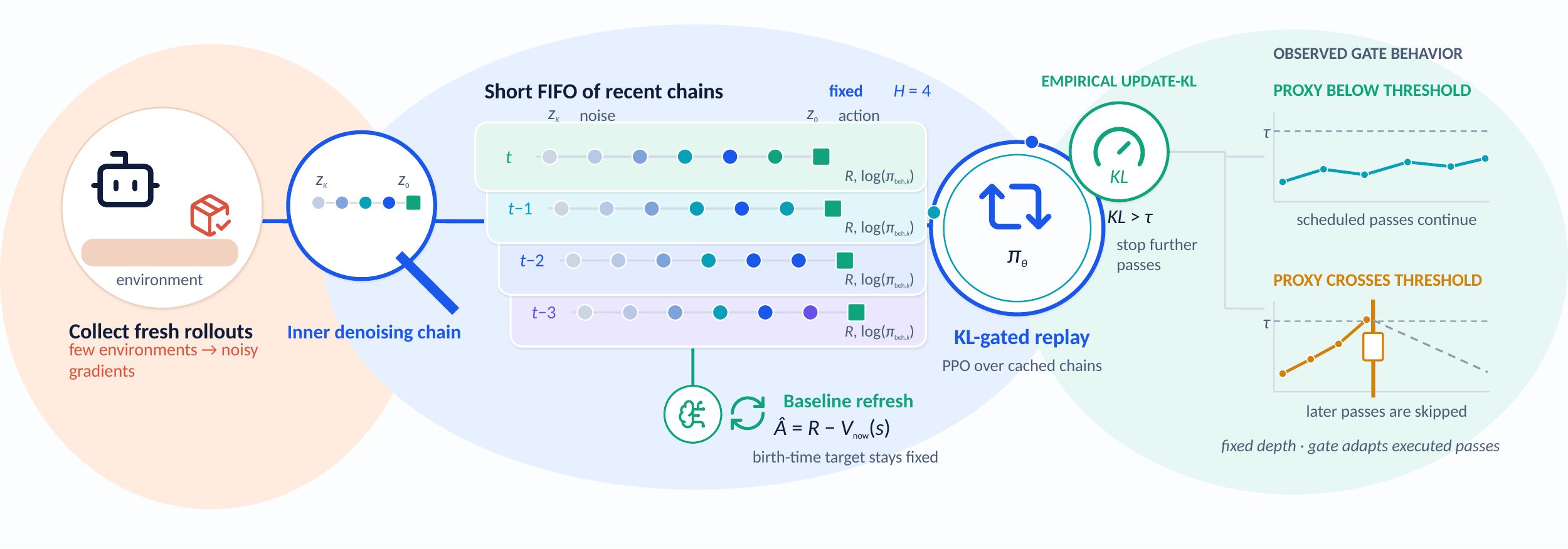}
\captionof{figure}{\textbf{CHORD overview.} Fresh chains enter a FIFO and are replayed
with stored behavior log-probabilities and current-critic re-baselining. With
$H{=}4$, an empirical KL gate continues passes below $\tau$ and skips later
passes after a crossing, so the update budget adapts without extra interaction.}
\label{fig:overview}
\end{minipage}\end{center}\end{@twocolumnfalse}}]
{\parindent=0pt {\large\bfseries Abstract\par}\vspace{6pt}

\small\noindent Diffusion Policy Policy Optimization (DPPO) treats the denoising chain as an
inner MDP, but its on-policy updates discard every chain after one iteration.
This is costly when environment interaction is scarce: on robomimic
\textsc{transport} with 10 parallel environments, DPPO collapses to 0.05
success. We introduce \textbf{CHORD} (Chain-Held Off-policy Replay for DPPO),
which retains the last $H$ iterations of denoising-chain transitions, uses
stored per-step log-probabilities as the behavior policy, re-baselines their
advantages with the current critic, and stops updates at a KL threshold.
CHORD adds no environment interaction or denoising-rollout value estimation.
With one fixed configuration across four domains, it reaches 0.52 success on
\textsc{transport}, improves both scarce \textsc{square} cells, and raises mean
Kitchen-\textsc{complete} performance at the scarcest budget from 2.02 to 4.00 of 4
subtasks; all three scarce robomimic cells replicate on pre-registered fresh seeds.
The remaining completed comparisons show no statistically resolved difference,
including dense locomotion. For an ideal
importance-weighted estimator, the MSE bound has a roughly $1/H$ variance term
and an $(H-1)^2$ squared-staleness term; its large-$H$ stationary approximation
gives $H^\star\!\propto(N\delta)^{-1/3}$ in batch size $N$ and policy drift
$\delta$. This ordering is qualitatively supported by depth ablations and
diagnostics. CHORD costs $1.24\times$ DPPO
wall-clock on \textsc{transport} while using identical environment data.\par}
\section{Introduction}
Diffusion policies capture multimodal continuous actions by denoising a random
action trajectory conditioned on observations \citep{chi2023diffusionpolicy}.
DPPO \citep{ren2024dppo} fine-tunes such policies with reinforcement learning
(RL): it views the reverse denoising process as an inner Markov decision
process (MDP) and applies PPO \citep{schulman2017ppo} to each chain transition.
This turns a strong imitation policy into a reward-optimized policy without
replacing its expressive action distribution.

DPPO is nevertheless strictly on-policy. Each iteration collects fresh
environment rollouts, performs several PPO epochs, and discards all resulting
denoising chains. That waste becomes damaging in the \emph{scarce regime}: few
parallel environments and sparse, long-horizon tasks. With only $n{=}10$
environments, the public DPPO recipe finishes robomimic \textsc{transport} at
$0.05$ success despite starting from a pretrained policy. More simulation can
help, but real-robot fine-tuning cannot provide it cheaply.

Off-policy diffusion RL commonly introduces a learned action value. DIPO,
IDQL, and related methods optimize a diffusion actor against $Q$
\citep{yang2023dipo,hansenestruch2023idql,wang2023dql}; OGPO estimates values
through groups of parallel denoising rollouts and a critic ensemble
\citep{ogpo2026}. We ask whether the chains that DPPO already generated can be
reused \emph{without} more simulation or rollout-based value estimation.

CHORD shows they can (Fig.~\ref{fig:overview}). It keeps a FIFO buffer of recent
chains and optimizes their union at every iteration. Two inexpensive
corrections make reuse practical. First, stored behavior log-probabilities
define PPO ratios without reconstructing an old policy. Second, a stored
return target is re-baselined with the current critic in one forward pass.
Because stale chains are useful only while the policy remains nearby, a single
KL threshold ends update passes when drift is high. The fixed setting
$H{=}4$, $\tau{=}0.003$ is used unchanged in all reported domains.

Our contributions are:
\begin{itemize}
\item A rollout-free replay mechanism for DPPO that adds no environment
interaction and costs $1.24\times$ DPPO wall-clock on the timed task.
\item A bias--variance account of chain replay. For an ideal exact importance-sampling
(IS) estimator, staleness bias grows linearly with age and a large-$H$
stationary approximation gives $H^\star\propto(N\delta)^{-1/3}$. A KL early
stop adapts the update budget to the observed drift regime.
\item Evaluation on robomimic, D3IL, Franka Kitchen, and Gym locomotion.
CHORD yields large point-estimate gains in sparse-reward scarce cells, including
$0.05\!\to\!0.52$ on \textsc{transport} and $2.02\!\to\!4.00$ on scarce
Kitchen, while dense locomotion supplies a boundary case with no resolved
advantage.
\end{itemize}

\section{Related Work}
\paragraph{Generative-policy RL.}
Diffusion and flow policies draw on DDPM, DDIM, score SDEs, flow matching, and
rectified flow \citep{ho2020ddpm,song2021ddim,song2021scoresde,
lipman2023flowmatching,liu2023rectifiedflow}. Diffuser and Decision Diffuser
generate trajectories or return-conditioned actions \citep{janner2022diffuser,
ajay2023decisiondiffuser}. DPPO is our direct ancestor; DDPO applies a related
policy-gradient view to images \citep{black2024ddpo}. Value-based approaches
include Diffusion-QL, IDQL, Q-score matching, DIPO, and Diffusion-DICE
\citep{wang2023dql,hansenestruch2023idql,psenka2024qsm,yang2023dipo,
mao2024diffusiondice}; DACER adds entropy-regulated online actor-critic training
\citep{wang2024dacer}, while FQL and FlowRL study flow policies
\citep{park2025fql,lv2025flowrl}.

\paragraph{Fine-tuning pretrained policies.}
Offline policy learning addresses distribution shift through BCQ, CQL, IQL,
TD3+BC, and EDAC \citep{fujimoto2019bcq,kumar2020cql,kostrikov2022iql,
fujimoto2021td3bc,an2021edac}; AWAC connects offline data to online fine-tuning
\citep{nair2020awac}.
DSRL searches a frozen policy's initial-noise space, EXPO learns residual
edits, and Q-chunking applies TD learning to action chunks
\citep{wagenmaker2025dsrl,dong2025expo,li2025qc}. OGPO full-fine-tunes with
replay and rollout-based group values \citep{ogpo2026}. ReinFlow, D$^2$PPO,
$\pi_{\rm RL}$, and NCDPO alter the parameterization, loss, or credit estimator
but remain on-policy
\citep{zhang2025reinflow,d2ppo2026,pirl2025,yang2025ncdpo}. Concurrent work
uses replay for diffusion RLHF \citep{zhu2026selective}; unlike that
reward-model setting, CHORD reuses control chains to update the full policy.

\paragraph{Off-policy correction and PPO sample reuse.}
Prioritized replay changes which stored transitions are revisited
\citep{schaul2016per}; TD3, SAC, REDQ, and RLPD illustrate replay-based
actor-critic learning \citep{fujimoto2018td3,haarnoja2018sac,chen2021redq,
ball2023rlpd}. Retrace, ACER, and V-trace
correct return or actor--learner mismatch \citep{munos2016retrace,wang2017acer,
espeholt2018impala}; ReF-ER constrains policies near replayed behavior
\citep{novati2019refer}, while hindsight replay relabels sparse goals
\citep{andrychowicz2017her}. Closest to CHORD, AMBER reuses PPO batches; GePPO,
PTR-PPO, partial-trajectory reuse, and convergence analyses characterize reuse
and its bias--variance tradeoff \citep{han2017amber,queeney2021geppo,
liang2021ptrppo,zheng2022vrer,zheng2021replay}. CHORD instead replays denoising
chains: the unit of replay is a full chain carrying per-step behavior
log-probabilities. Two differences are concrete. AMBER keeps the advantages
computed at collection time, whereas CHORD re-baselines them with the current
critic, which the ablation shows is worth $0.10$ success. And where the
convergence analyses give rate-order conditions on reuse, we minimize the
estimator MSE explicitly to obtain a depth rule, $H^\star\propto(N\delta)^{-1/3}$,
that we then test.

\section{Method}
\paragraph{DPPO background.}
At observation $s$, a diffusion policy draws $z_K\!\sim\!\mathcal N(0,I)$ and
generates an action $a=z_0$ through
$z_K\!\to z_{K-1}\!\to\cdots\to z_0$, with
$z_{k-1}\sim\mathcal N(\mu_\theta(z_k,s,k),\sigma_k^2)$. DPPO treats each
denoising step as an inner-MDP action, attaches the environment advantage to
the chain using generalized advantage estimation \citep{schulman2015gae}, and
applies PPO to
$\log\pi_\theta(z_{k-1}\mid z_k,s)$. We retain DPPO's architecture, clipped
surrogate, dimension-normalized chain ratio, advantage clipping, and
optimization settings; only the update data and staleness handling change.

\paragraph{Chain-held replay.}
At iteration $t$, CHORD stores each sample
\[
e=(s,z_{0:K},R,V_{\rm birth},A_{\rm birth},
\{\ell_{{\rm beh},k}\}_{k=1}^{K},t_{\rm birth})
\]
in a FIFO buffer $\mathcal B$ of the latest $H$ iterations. Here $R$ is the
fixed birth-time GAE-$\lambda$ target and
$\ell_{{\rm beh},k}=\log\pi_{\rm beh}(z_{k-1}\mid z_k,s)$. Each PPO update
trains on $\mathcal D=\bigcup_{j=t-H+1}^{t}\mathcal B_j$, so the policy sees up to $H$ times as many already-collected chain transitions.

\paragraph{Current-critic re-baselining.}
An advantage centered on an old critic becomes noisy as the value function
changes. CHORD replaces its recomputable baseline component by
\begin{equation}
A_{\rm replay}=\big(R-V_{\phi,\rm now}(s)\big)\lambda^{t-t_{\rm birth}},
\label{eq:rebaseline}
\end{equation}
using one critic evaluation and $\lambda{=}1$ in all main runs. This does not
refresh the stored GAE target's residual policy dependence; drift control
limits that uncorrected component. Removing re-baselining reduces scarce
\textsc{transport} success by $0.10$ (Table~\ref{tab:ablation}).

\paragraph{Stored behavior ratios.}
For a replayed transition, PPO's old log-probability is exactly the value
stored when the sample was born. As in DPPO, the implemented ratio is the
geometric-mean (dimension-normalized) ratio
\begin{equation}
\widetilde r=\exp\!\left(\overline{\log\pi_\theta}
-\overline{\log\pi_{\rm beh}}\right),
\label{eq:ratio}
\end{equation}
followed by DPPO's hard log-probability clamp and PPO clipping. At age zero,
this is exactly DPPO's update. No old network or behavior-policy approximation
is needed.

\paragraph{An adaptive update budget.}
Naively replaying $H$ slices also permits more optimizer steps per environment
step, which can overshoot on a rapidly changing policy. After every PPO pass,
CHORD measures the implementation's $k_3$ KL statistic and stops when it
exceeds $\tau{=}0.003$. The pass that crosses the threshold is retained. On
low-drift \textsc{transport}, this condition never binds; on high-drift D3IL,
it cuts the executed update budget to $0.2$--$0.5$ near unstable iterations.
The statistic is an empirical, dimension-normalized proxy; it does not bound the
full-chain worst-state KL. Its role is related to classical
trust-region policy optimization and monotonic-improvement analyses
\citep{kakade2002approximately,schulman2015trpo,achiam2017cpo}, though the
guarantees there do not carry over.

\begin{algorithm}[t]
\caption{CHORD update at iteration $t$}
\label{alg:chord}
\begin{algorithmic}[1]
\STATE Collect $n$ fresh chains with DPPO.
\STATE Store $(s,z_{0:K},R,V_{\rm birth},A_{\rm birth},
\ell_{\rm beh},t)$ in depth-$H$ FIFO buffer $\mathcal B$.
\STATE $\mathcal D\leftarrow\bigcup_{j=t-H+1}^{t}\mathcal B_j$.
\FOR{PPO epoch $=1,2,\ldots$}
  \FOR{minibatch in $\mathcal D$}
    \STATE $A\leftarrow R-V_{\phi,\rm now}(s)$
    \STATE $\widetilde r\leftarrow
    \exp(\overline{\log\pi_\theta}-\overline{\ell_{\rm beh}})$
    \STATE Update $\theta,\phi$ with DPPO's clipped loss.
  \ENDFOR
  \STATE \textbf{if} measured $k_3\text{-KL}>\tau$ \textbf{then break}
\ENDFOR
\end{algorithmic}
\end{algorithm}

\section{Why Replay Helps and When It Fails}

\paragraph{Scope of claims.}
Three classes of statement recur below, and we tag them (P)/(M)/(H) instead of
repeating the caveats at each use. \emph{(P) Proven:} theorems about the ideal
exact-IS estimator \eqref{eq:est} under the stated idealizations (exact
stored-behavior ratio, no clipping, Monte-Carlo return targets, and
equal-variance independent slices where noted); they give no guarantees for the
implemented code. \emph{(M) Measured:} instrumented diagnostics of the
implementation (Figs.~\ref{ext:fig:variance} and~\ref{ext:fig:agespectrum}), which are single-seed descriptive
probes without cross-seed uncertainty. \emph{(H) Hypothesized:} variance
reduction as the leading mechanism hypothesis; the replay/trust-region factorial
attributes the gain to replay, but controls separating variance reduction from
data diversity, regularization, and optimization effects remain open.

We formalize the central tradeoff for an ideal estimator. Let iteration
$t-a$ provide $N$ i.i.d. samples from state distribution $d_{t-a}$ and policy
$\pi_{t-a}$. At iteration $t$, consider its exact-IS gradient estimate
\begin{equation}
\widehat g_{t,a}=\frac1N\sum_{(s,c,R)\in\mathcal D_{t-a}}
w(s,c)\nabla\log\pi_t(c\mid s)\,[R-b(s)],
\label{eq:est}
\end{equation}
where $c$ denotes a complete chain and
$w=\pi_t(c\mid s)/\pi_{t-a}(c\mid s)$. Let $g_t$ be the current on-policy
gradient.

\begin{assumption}[Drift and regularity]
For every adjacent policy in the buffer and every state,
$\mathrm{KL}(\pi_{j+1}(\cdot\mid s)\|\pi_j(\cdot\mid s))\le\delta$.
Rewards, advantages, and scores are bounded.
\end{assumption}
The ideal analysis assumes bounded score-weighted importance terms. CHORD's
Gaussian implementation instead uses DPPO's normalized ratio and hard
log-probability clamp, so the analysis here is class (P).

\begin{lemma}[Age-linear staleness bias]
\label{lem:bias}
For a constant $\kappa$ determined by the reward, advantage, score, and
discount bounds,
\[
\|\mathbb E[\widehat g_{t,a}]-g_t\|
\le \kappa a\sqrt{\delta/2}.
\]
\end{lemma}
The result follows by telescoping adjacent policies, applying Pinsker's
inequality, and bounding both state-distribution and return shift. Thus the
oldest slice is not intrinsically invalid; its error is age multiplied by the
rate at which the policy moves. Proofs and constants are in the supplementary.

\begin{proposition}[Bias--variance tradeoff]
\label{prop:bv}
Let $\widehat g_H=H^{-1}\sum_{a=0}^{H-1}\widehat g_{t,a}$. Conditional on the
realized policy sequence, assume slices are independent and each sample has
variance $\sigma_a^2$. Then
\[
\operatorname{MSE}(\widehat g_H)\le
\frac1{H^2}\sum_{a=0}^{H-1}\frac{\sigma_a^2}{N}
+\frac{\kappa^2\delta}{8}(H-1)^2.
\]
For approximately equal slice variances, the large-$H$ approximation to the
stationary point gives $H^\star\propto(N\delta)^{-1/3}$.
\end{proposition}
The proposition predicts (P1) deeper replay on low-drift tasks but a small
$H^\star$ on high-drift tasks, and (P2) diminishing benefit as $N$ grows
because replay can remove at most the on-policy variance $\sigma^2/N$.

\begin{proposition}[Current-critic re-baselining]
\label{prop:baseline}
For the exact-IS estimator in Eq.~\eqref{eq:est}, every measurable state-only
baseline $b(s)$ gives the same expectation. Its excess variance over the
per-state optimum $b^\star$ is
\[
\operatorname{Var}(b)-\operatorname{Var}(b^\star)
=\frac1N\mathbb E_s\!\left[\rho(s)(b(s)-b^\star(s))^2\right],
\]
where
$\rho(s)=\mathbb E_c[w^2\|\nabla\log\pi_t(c\mid s)\|^2\mid s]\ge0$.
Thus replacing $V_{\rm birth}$ by $V_{\phi,\rm now}$ reduces variance whenever
critic drift dominates the current critic's error relative to $b^\star$.
\end{proposition}
The expectation is unchanged because exact action IS restores
$\mathbb E_{c\sim\pi_t}[\nabla\log\pi_t]=0$. The variance conclusion is
conditional, since $b^\star$ is unknown; the $0.10$ end-to-end ablation is its
empirical support. Dimension normalization also prevents exact cancellation
in the implemented estimator, and the supplementary bounds that leakage.

\begin{lemma}[Gap induced by PPO clipping]
\label{lem:clip}
Let $A$ be bounded by $A_{\max}$, the score norm by $G$, and
\[
C=\{w>1+\epsilon,A>0\}\cup\{w<1-\epsilon,A<0\}
\]
be the improving-direction clip set. The gradient of PPO's pessimistic
surrogate equals the unclipped gradient outside $C$ and is zero on $C$; hence
\begin{align*}
\|\mathbb E[\widehat g^{\rm PPO}_{t,a}]
-\mathbb E[\widehat g_{t,a}]\|
&\le GA_{\max}\mathbb E[w\mathbf 1_C]\\
&\le GA_{\max}\big(\mathbb E|w-\operatorname{clip}(w)|\\
&\hspace{42pt}+(1+\epsilon)\Pr(C)\big).
\end{align*}
\end{lemma}
On the implemented normalized-ratio scale, clipping is rare on
\textsc{transport} (clip mass at most $0.002$) and becomes substantial for
stale D3IL samples ($0.16$--$0.18$ at age three). These measurements diagnose
CHORD's clipping behavior, but do not bound the separate normalization gap to
exact chain IS.

The same decomposition gives a one-update performance statement. For slice
weights $q_a\ge0$, $\sum_aq_a=1$, define the ideal replay surrogate
\[
L_H(\theta)=\sum_{a=0}^{H-1}q_a\,
\mathbb E_{d_{t-a},\pi_{t-a}}
\left[\frac{\pi_\theta(c\mid s)}{\pi_{t-a}(c\mid s)}
A^{\pi_t}(s,c)\right].
\]
Combining the performance-difference lemma with Lemma~\ref{lem:bias} yields
\begin{align}
J(\pi_\theta)-J(\pi_t)\ge {}&(1-\gamma)^{-1}L_H(\theta)
-\tfrac12 C_\pi\mathrm{KL}_{\max}(\pi_\theta\|\pi_t)\nonumber\\
&-C_s\sum_aq_a a\sqrt{\delta/2}
-\varepsilon_A-\varepsilon_{\rm clip},
\label{eq:improvement}
\end{align}
where $C_\pi=4\gamma A_{\max}/(1-\gamma)^2$,
$C_s=2\gamma A_{\max}/(1-\gamma)^2$, and the final terms are the
advantage-estimation and clipping gaps. Equation~\eqref{eq:improvement} says
that the replay surrogate pays separately for the candidate policy shift,
the age-weighted staleness of its data, and standard estimator errors. It
bounds a single ideal surrogate update, not the full SGD loop or the implemented
normalized estimator.

\paragraph{Predictions and their limits.}
The monitored drift proxy is about $6\!\times\!10^{-5}$ on
\textsc{transport}, $50\times$ below $\tau$, versus
$1.4\!\times\!10^{-3}$ on capped D3IL and roughly $10^{-2}$ without the cap.
This ordering is consistent with a longer useful replay horizon on
\textsc{transport} than on D3IL. It is not a numerical validation of the cubic
law: the tasks differ in $N$, chain dimension, and unknown constants, and the
dimension-normalized KL is not chain-KL-comparable across tasks. We therefore
use P1 only as an ordering test and P2 only as a within-task scarcity test.
Kitchen and locomotion were added after these predictions and the
configuration were frozen; Kitchen was directionally consistent with the
low-drift sparse pattern, while scarce dense \textsc{hopper} showed no resolved
gain. Thus environment count alone is an incomplete proxy for $N$; reward
informativeness is one plausible additional factor.

\paragraph{Further consequences.}
The supplementary proves a chain-KL decomposition, Gaussian log-ratio law,
and small-drift bias--variance asymmetry. Its water-filling age-weight program
shows that uniform weights ($\lambda{=}1$) are bound-optimal at low drift and
within $8.2\%$ of its optimum in measured regimes, which is why we tune depth instead of adding
another decay schedule. These results retain the main propositions' idealized
exact-IS scope.

\paragraph{Scope.}
They analyze a
complete chain with exact IS, no PPO clipping, and a Monte-Carlo target;
CHORD uses the normalized ratio in Eq.~\eqref{eq:ratio}, clipping, and a stored
GAE target. The supplementary characterizes normalization and ideal-ratio
clipping and reports implementation-scale diagnostics, but the frozen part of GAE staleness remains
unobserved, and the KL gate measures a minibatch average rather than the
assumption's all-state chain KL. Final-policy claims below are therefore
empirical, and the cubic depth law is tested qualitatively, not as a calibrated
prediction.

\begin{table}[t]
\centering
\footnotesize
\setlength{\tabcolsep}{3pt}
\begin{tabular}{@{}p{0.20\columnwidth}p{0.34\columnwidth}p{0.38\columnwidth}@{}}
\toprule
Result & Analysis object & Implementation gap / evidence \\
\midrule
Lemma~\ref{lem:bias} & exact chain IS; MC target; all-state KL
& normalized/clipped ratio; stored GAE; per-age drift measured \\
Prop.~\ref{prop:bv} & independent, near-equal-variance slices
& age variances measured flat; independence remains idealized \\
Prop.~\ref{prop:baseline} & exact-IS baseline cancellation
& normalized-ratio leakage bounded; $0.10$ ablation \\
KL early stop & adjacent-policy worst-state KL
& mixed-age minibatch $k_3$ proxy; no conversion claimed \\
\bottomrule
\end{tabular}
\caption{\textbf{Theory--implementation bridge.} Proofs describe an ideal
estimator; code-level claims are explicitly measured or bounded.}
\label{tab:bridge}
\end{table}

\section{Experiments}
\paragraph{Setup.}
We build on the official DPPO implementation and checkpoints. The domains are
robomimic \citep{mandlekar2021robomimic} (four sparse-reward manipulation
tasks), D3IL \textsc{avoiding} \citep{jia2024d3il} (three obstacle-avoidance
modes), Franka Kitchen (0--4 staged sparse-reward subtasks), and Gym locomotion
(dense episode return). The same CHORD configuration ($H{=}4$,
$\tau{=}0.003$, re-baselining on) is used throughout without per-task tuning.
Unless marked, results use three seeds; the three headline robomimic cells use
five matched seeds. We report mean$\pm$population standard deviation of the
final evaluation window. Five-seed extensions were launched after seeing the
three-seed results and are exploratory; all per-seed values, paired tests,
protocol details, and the frozen confirmatory protocol appear in the
supplementary.

\paragraph{Statistical convention.}
Both methods use the same seed IDs, so we treat the paired differences as primary. For the three tested
five-seed cells, we use one-sided exact sign tests and Holm correction across
cells. All fifteen exploratory paired differences are positive (per-cell
$p{=}1/32$; Holm $0.094$, not familywise significant). A pre-registered
replication on fresh seeds has since replicated all three cells
(\emph{Pre-registered replication}, below). Unpaired
Mann--Whitney tests are sensitivity checks only. Three-seed domain extensions
are descriptive and support ``no statistically resolved difference,'' not
equivalence. The same language applies to the negative locomotion point estimates.

D3IL and scarce \textsc{transport} and \textsc{square} run 100 fine-tuning
iterations; \textsc{lift}, \textsc{can}, and \textsc{square} at $n{=}10$ run 80 and
\textsc{transport} at $n{=}25$ runs 60. Robomimic evaluates every ten iterations, and
the final window always averages a run's last three evaluations, with one rollout
across the task's $n$ parallel environments per evaluation. The frozen pretrained \textsc{transport}
checkpoint scores $0.17$, so both DPPO's $0.047$ and the $Q$-based zeros are
fine-tuning collapses rather than weak initialization. Runs use one GB10 GPU;
Hydra configurations, evaluation series, and code accompany the supplement.

\begin{table*}[t]
\centering
\small
\renewcommand{\arraystretch}{0.96}
\begin{tabular}{llcccc}
\toprule
& Task (regime) & DPPO & DIPO & IDQL & \textbf{CHORD (ours)} \\
\midrule
\multirow{4}{*}{\rotatebox[origin=c]{90}{\scriptsize\shortstack{robomimic\\$n{=}10$}}}
& \textsc{lift}      & $0.967 \pm 0.018$ & $0.961 \pm 0.032$ & $0.975 \pm 0.007$ & $0.983 \pm 0.007$ \\
& \textsc{can}       & $0.958 \pm 0.012$ & $0.581 \pm 0.055$ & $0.164 \pm 0.049$ & $0.958 \pm 0.012$ \\
& \textsc{square}    & $0.639 \pm 0.020$ & $0.183 \pm 0.024$ & $0.189 \pm 0.004$ & $0.639 \pm 0.037$ \\
& \textsc{transport} & $0.047 \pm 0.051$ & $0.000 \pm 0.000$ & $0.000 \pm 0.000$ & $\mathbf{0.523 \pm 0.089}$ \\
\midrule
\multirow{3}{*}{\rotatebox[origin=c]{90}{\scriptsize\shortstack{scarce\\regime}}}
& \textsc{transport} $n{=}25$ & $0.327 \pm 0.083$ & $0.002 \pm 0.002$ & $0.003 \pm 0.003$ & $\mathbf{0.561 \pm 0.021}$ \\
& \textsc{square} $n{=}5$     & $0.513 \pm 0.056$ & $0.278 \pm 0.082$ & $0.100 \pm 0.041$ & $\mathbf{0.657 \pm 0.073}$ \\
& \textsc{square} $n{=}3$     & $0.383 \pm 0.090$ & $0.278 \pm 0.060$ & $0.056 \pm 0.000$ & $\mathbf{0.561 \pm 0.057}$ \\
\midrule
\multirow{3}{*}{\rotatebox[origin=c]{90}{\scriptsize\shortstack{D3IL\\(0--100)}}}
& \textsc{avoid} m1 & $94.8 \pm 2.9$ & $30.6 \pm 5.0$ & $8.0 \pm 3.2$ & $97.9 \pm 4.0$ \\
& \textsc{avoid} m2 & $87.8 \pm 2.2$ & $39.1 \pm 2.7$ & $14.5 \pm 7.1$ & $93.8 \pm 6.2$ \\
& \textsc{avoid} m3 & $93.2 \pm 3.1$ & $37.8 \pm 12.9$ & $40.5 \pm 4.5$ & $91.1 \pm 1.6$ \\
\midrule
\multirow{4}{*}{\rotatebox[origin=c]{90}{\scriptsize\shortstack{Kitchen\\(0--4)}}}
& \textsc{complete}          & $4.00 \pm 0.00$ & $0.67 \pm 0.47$ & $0.00 \pm 0.00$ & $4.00 \pm 0.00$ \\
& \textsc{mixed}             & $3.32 \pm 0.48$ & $0.00 \pm 0.00$ & $0.01 \pm 0.01$ & $3.33 \pm 0.48$ \\
& \textsc{partial}           & $3.03 \pm 0.03$ & $0.33 \pm 0.47$ & $0.18 \pm 0.06$ & $\mathbf{3.66 \pm 0.48}$ \\
& \textsc{complete} $n{=}10$ & $2.02 \pm 0.03$ & $0.67 \pm 0.47$ & $0.00 \pm 0.00$ & $\mathbf{4.00 \pm 0.00}$ \\
\midrule
\multirow{4}{*}{\rotatebox[origin=c]{90}{\scriptsize\shortstack{locomotion\\(return)}}}
& \textsc{hopper}      & $2923 \pm 102$ & $2599 \pm 72$ & $3037 \pm 39$ & $2738 \pm 175$ \\
& \textsc{walker2d}    & $3699 \pm 180$ & $2944 \pm 141$ & $4144 \pm 94$ & $3519 \pm 41$ \\
& \textsc{halfcheetah} & $5008 \pm 25$ & $4916 \pm 129$ & $4684 \pm 39$ & $4836 \pm 36$ \\
& \textsc{hopper} $n{=}8$ & $2586 \pm 148$ & $2775 \pm 74$ & $2957 \pm 95$ & $2600 \pm 23$ \\
\bottomrule
\end{tabular}
\caption{\textbf{Main results.} Mean$\pm$population std; five seeds for
\textsc{transport} $n{=}10$ and \textsc{square} $n{=}5,3$, three elsewhere.
Units are success rate (robomimic), reward (D3IL, $0$--$100$), completed
subtasks (Kitchen, $0$--$4$), and return (locomotion). Bold is a descriptive
effect-size highlight, not an inference claim. Outside robomimic, DIPO/IDQL use domain-adapted actor
configurations with unchanged algorithm hyperparameters. Protocols, paired
inference, and adaptation details are in the supplement.}
\label{tab:main}
\end{table*}

\paragraph{Sparse-reward scarce regimes.}
On \textsc{transport} at $n{=}10$, CHORD reaches $0.523$ while DPPO reaches
$0.047$ and both $Q$-based baselines reach zero (Table~\ref{tab:main}). All
five matched-seed CHORD--DPPO differences are positive (mean difference
$+0.477$, exploratory 95\% CI $[0.35,0.60]$). The $Q$-based baselines are not
straw men: they reach $0.96$--$0.98$ on \textsc{lift} and DIPO reaches $0.58$ on
\textsc{can}. They fall off the difficulty cliff \emph{earlier} than on-policy
DPPO, which is the point: in this regime the fix is not to add a $Q$-critic but
to reuse the on-policy chains already collected. The gain shrinks to $+0.234$
at $n{=}25$, consistent with P2. The pattern is not task-specific: reducing
\textsc{square} from $n{=}10$ to $5$ and $3$ lowers DPPO from $0.639$ to
$0.513$ and $0.383$, whereas CHORD retains $0.657$ and $0.561$; again all
five paired differences in each scarce cell are positive.

\begin{figure*}[t]
\centering
\includegraphics[width=.98\textwidth]{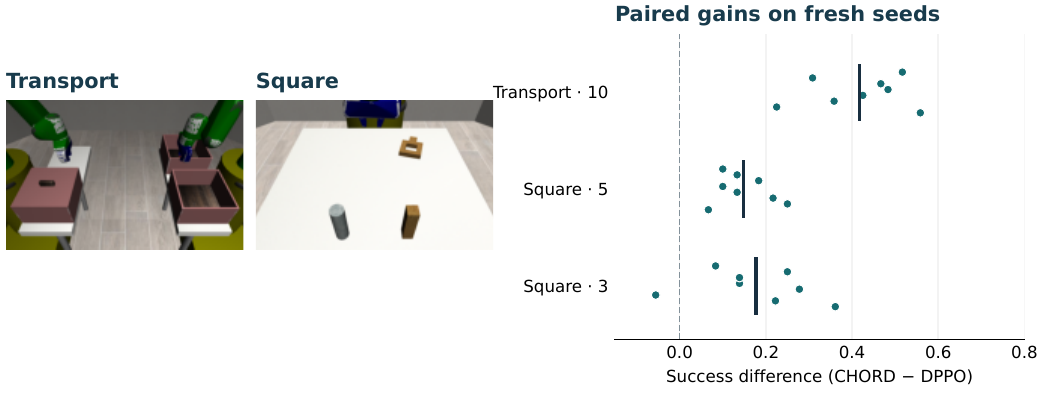}
\caption{\textbf{Replication in scarce manipulation tasks.} Left: simulator reset states for the two robomimic tasks. Right: each dot is the CHORD minus DPPO final-window success difference for one matched seed (47--54). Dark ticks mark paired means. Row labels give the number of parallel environments.}
\label{fig:freshpairs}
\end{figure*}
\paragraph{Pre-registered replication.}
Those three cells were re-run on fresh seeds $47$--$54$ under a protocol frozen
before the new runs started: eight pairs per cell, $48$ runs, with a count-based
paired sign test as the primary statistic. All three replicated.
\textsc{transport} $n{=}10$: $8/8$ pairs positive, $p{=}0.0039$ (Holm $0.012$),
paired mean $+0.418$, $95\%$ CI $[+0.32,+0.51]$. \textsc{square} $n{=}5$: $8/8$,
$p{=}0.0039$ (Holm $0.012$), $+0.148$ $[+0.10,+0.20]$. \textsc{square} $n{=}3$:
$7/8$, $p{=}0.035$ (Holm $0.035$), $+0.177$ $[+0.07,+0.29]$. The protocol and the
per-seed series of all $48$ runs are in the supplement.

Kitchen was added after the theory and configuration were fixed. From its
low-drift probe we expected no degradation at $n{=}40$ and a wider gap in the scarce
\textsc{complete} cell. Results are directionally consistent with that protocol:
\textsc{complete} has identical ceiling means at $n{=}40$, \textsc{partial}'s
mean rises from $3.03$ to $3.66$, and scarce \textsc{complete}'s from $2.02$ to
$4.00$. This adds a third domain with the same qualitative point-estimate pattern.

Two additional checks suggest that the failure is not peculiar to the three
table baselines. DPPO's replay-weighted-regression baseline DAWR falls from the
pretrained $0.17$ to $0.000$ on \textsc{transport} (three seeds), and DSRL's
initial-noise-space SAC \citep{wagenmaker2025dsrl} ends at $0.00$ in a
same-protocol single-seed run. On scarce Kitchen-\textsc{complete}, the
authors' released ReinFlow checkpoint starts stronger than ours ($3.7/4$) but
fine-tuning finishes at $0.54\pm0.77$; CHORD reaches $4.00\pm0.00$. ReinFlow
uses a different flow policy and checkpoint, so this is evidence about the
scarce on-policy failure mode rather than a like-for-like ranking.

\paragraph{Which baselines we ran, and which we did not.}
The table compares against DPPO, our direct ancestor, and the two $Q$-based
diffusion-RL methods with public implementations that run in the same harness
(DIPO, IDQL); DAWR, DSRL, and ReinFlow extend that set above. We do not report
OGPO accuracy. Its value estimate comes from parallel denoising rollouts, the
cost CHORD is built to avoid, and at matched task, hardware, and steps it needs
$185$ ms per transition against CHORD's $8.6$ ms, which puts a multi-seed sweep
out of reach on a single GPU; we report that measured cost instead. NCDPO had no
public implementation at submission time.

\paragraph{Where replay has no resolved advantage.}
At $n{=}10$, CHORD and DPPO have no statistically resolved difference on the
three easy robomimic tasks or any D3IL mode; this is not an equivalence claim.
Within the resolution of three seeds, dense-locomotion performance is broadly
similar, although CHORD's point estimates are somewhat lower. The scarce
\textsc{hopper} $n{=}8$ cell in Table~\ref{tab:main} is also unresolved
($2586\pm148$ versus $2600\pm23$). These data establish neither equivalence nor
a locomotion degradation; they mark a boundary where the large
sparse-manipulation gains do not clearly transfer.

\paragraph{Depth, correction, and update-budget ablations.}
Table~\ref{tab:ablation} tests the components on low-drift
\textsc{transport} and the depth limit on high-drift D3IL. On
\textsc{transport}, the point estimate rises through $H{=}4$, while $H{=}8$
is not resolved from it at three seeds. On D3IL, $H{=}8$ collapses even with
the trust region. This is qualitatively consistent with P1: the useful replay
horizon is longer when drift is low. Removing re-baselining lowers the mean by
$0.10$. Matching CHORD's total optimizer steps to DPPO retains most of the
point-estimate gain ($0.411$), so extra steps alone do not account
for the full gap; variance reduction remains a mechanism hypothesis
because this control does not separate it from replay diversity or
regularization.
A completed $2\!\times\!2$ replay/trust-region factorial in the supplementary
identifies replay as the active factor in the low-drift comparison; on D3IL,
removing the trust region is unstable, which is why the same fixed configuration
uses both components.
Specifically, the four \textsc{transport} means are $0.047$, $0.045$, $0.528$,
and $0.523$ for $H1$-off, $H1$-on, $H4$-off, and $H4$-on. The replay main
effect is $+0.48$ and positive on every matched seed; the trust-region main
effect and interaction are both $-0.003$. Their 90\% intervals lie within the
pre-specified $\pm0.10$ negligible-effect band. Thus the trust region is inert
where drift is low, while Table~\ref{tab:ablation}'s D3IL controls show why it
is needed under high drift. Within replay itself, however, the factorial cannot
separate variance reduction from diversity or regularization.

\begin{table}[t]
\centering
\small
\setlength{\tabcolsep}{4pt}
\begin{tabular}{llr}
\toprule
Task & Configuration & Final \\
\midrule
\multirow{5}{*}{\textsc{transport}}
 & CHORD $H{=}2$ & $0.308\pm 0.058$ \\
 & CHORD $H{=}4$ (default) & $0.544\pm 0.109$ \\
 & CHORD $H{=}8$ & $0.569\pm 0.008$ \\
 & no re-baseline & $0.439\pm 0.102$ \\
 & matched update budget & $0.411\pm 0.090$ \\
\midrule
\multirow{3}{*}{D3IL m1}
 & $H{=}4$, trust region & $97.9\pm4.0$ \\
 & $H{=}4$, no trust region & $84.4\pm13.8$ \\
 & $H{=}8$, trust region & $4.6\pm6.5$ \\
\bottomrule
\end{tabular}
\caption{\textbf{Ablations} (three seeds). On \textsc{transport}, $H{=}4$ and
$H{=}8$ are unresolved; on D3IL, $H{=}8$ collapses. Re-baselining and
update-budget controls have positive mean gaps.}
\label{tab:ablation}
\end{table}

\section{Anatomy of Chain Replay}
The end-to-end results summarize where CHORD has positive and unresolved
outcomes; we next inspect the two
terms in Proposition~\ref{prop:bv}. These probes instrument the implemented
estimator, not the ideal one, and use a single seed, so we read them as
descriptive mechanism evidence; they do not estimate final-policy uncertainty.

\begin{figure}[t]
\centering
\includegraphics[width=\columnwidth]{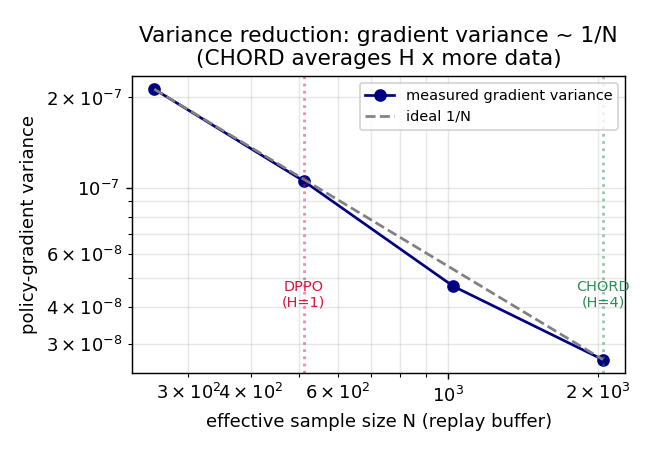}
\caption{\textbf{The variance channel, measured.} Measured policy-gradient variance
vs.\ the effective sample size induced by replay depth $H$. Concatenating $H$
iterations of chains lowers gradient variance along the $\propto 1/N$ trend
(dashed). DPPO is $H{=}1$; CHORD's default is $H{=}4$. Single-seed
instrumented probe on \textsc{transport} $n{=}10$: minibatch
policy-gradient variance at fixed policy per depth; descriptive, no
cross-seed uncertainty.}
\label{ext:fig:variance}
\end{figure}

\paragraph{Gradient variance at a fixed policy.}
On scarce \textsc{transport}, adding recent slices increases the number of chains available for each gradient estimate. At a fixed policy, measured minibatch gradient variance falls approximately inversely with batch size, and the signal-to-noise ratio rises (Fig.~\ref{ext:fig:variance}). This single-seed probe isolates sampling variability at that checkpoint. The final-policy comparison also includes the effects of replay diversity and optimization.

\begin{figure*}[t]
\centering
\includegraphics[width=0.97\textwidth]{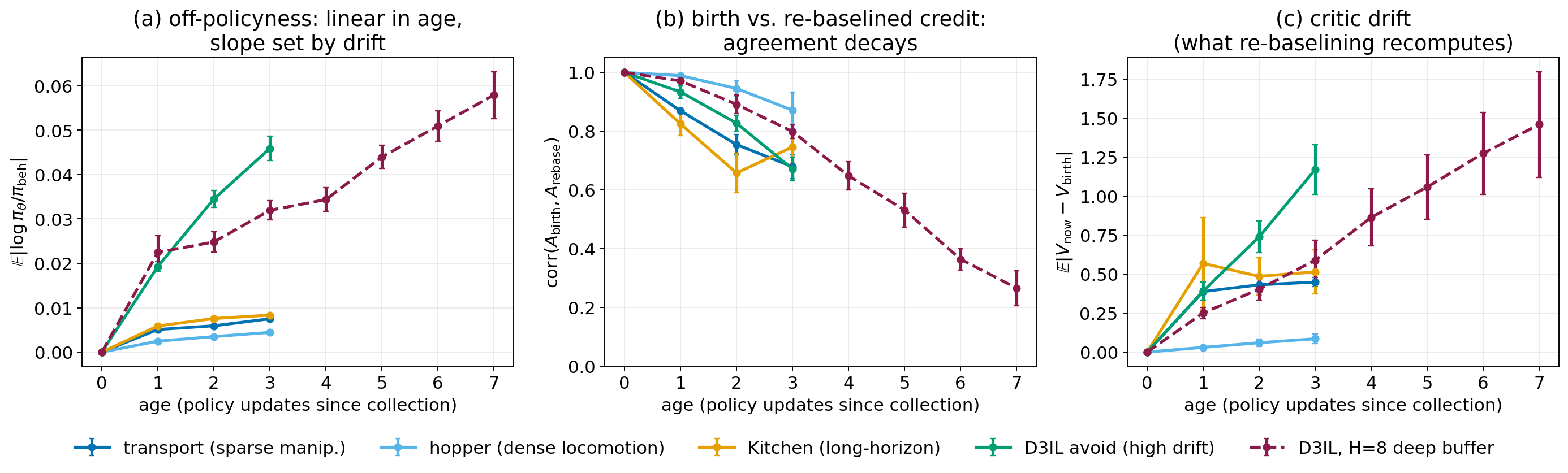}
\caption{\textbf{Drift, not age per se, sets the shelf life of a replayed
chain: per-age anatomy of the buffer across four domains.}
$x$-axes: buffer age $a$ (policy updates since collection, as in
Table~\ref{ext:tab:diag}). \emph{Left:} off-policyness of stored chains,
$\mathbb{E}|\log \pi_\theta/\pi_{\text{beh}}|$, linear in age in
\emph{every} domain, matching the linear-in-age growth
Lemma~\ref{ext:lem:bias} assumes, but with slopes spanning an order of
magnitude (\textsc{hopper} $0.004$ $<$ \textsc{transport} $0.007$ $<$
\textsc{Kitchen} $0.008$ $\ll$ D3IL $0.046$ at update-age $3$).
\emph{Middle:} the \emph{target disagreement} between the two available
approximations of the stored credit,
$\mathrm{corr}(A_{\text{birth}}, A_{\text{rebaselined}})$; neither is
ground truth, and both share the frozen return target $R$, so this panel
tracks the baseline-drift component of staleness only (monotone on D3IL,
noisier and non-monotone in the low-drift domains). On D3IL it decays to
$0.27$ by age $7$, the proximate correlate of the $H{=}8$ collapse
(the two credit estimates decorrelate: sign agreement $0.45$ at age $7$).
\emph{Right:} the critic drift $|V_{\text{now}} - V_{\text{birth}}|$ that
re-baselining corrects with one forward pass. Error bars: standard error
over the pooled per-minibatch diagnostics of single-seed instrumented
probes (no cross-seed uncertainty).}
\label{ext:fig:agespectrum}
\end{figure*}

\paragraph{Per-age validity.}
Figure~\ref{ext:fig:agespectrum} opens the replay buffer by age. The absolute log
ratio is approximately age-linear, consistent with Lemma~\ref{lem:bias}'s
telescoping structure, but
the slopes differ by an order of magnitude: at age three they are $0.004$ on
\textsc{hopper}, $0.007$ on \textsc{transport}, $0.008$ on Kitchen, and
$0.046$ on D3IL. On D3IL, birth and re-baselined credits reach correlation
$0.27$ and sign agreement $0.45$ by age seven, where $H{=}8$ collapses. The
two advantage estimates share their frozen GAE target, so their disagreement measures the baseline change. The downstream target error is unmeasured.

Importance-weight variance is not the dominant pattern in these diagnostics.
On CHORD's
dimension-normalized scale, the measured second moment
$\mathbb E[\widetilde r^2]$ never exceeds $1.014$, including D3IL $H{=}8$;
per-age gradient variance never exceeds that of the fresh slice. In contrast,
the squared deviation between replayed and fresh gradients grows with depth on
D3IL. Together with Fig.~\ref{ext:fig:biasvar}, this supports a
variance-down/staleness-up account: measured sampling variance falls as slices
are added, while high drift eventually changes their gradient direction.
Because the fresh gradient is itself noisy, the deviation is a trend diagnostic
rather than a calibrated bias estimate.

\begin{figure}[t]
\centering
\includegraphics[width=\columnwidth]{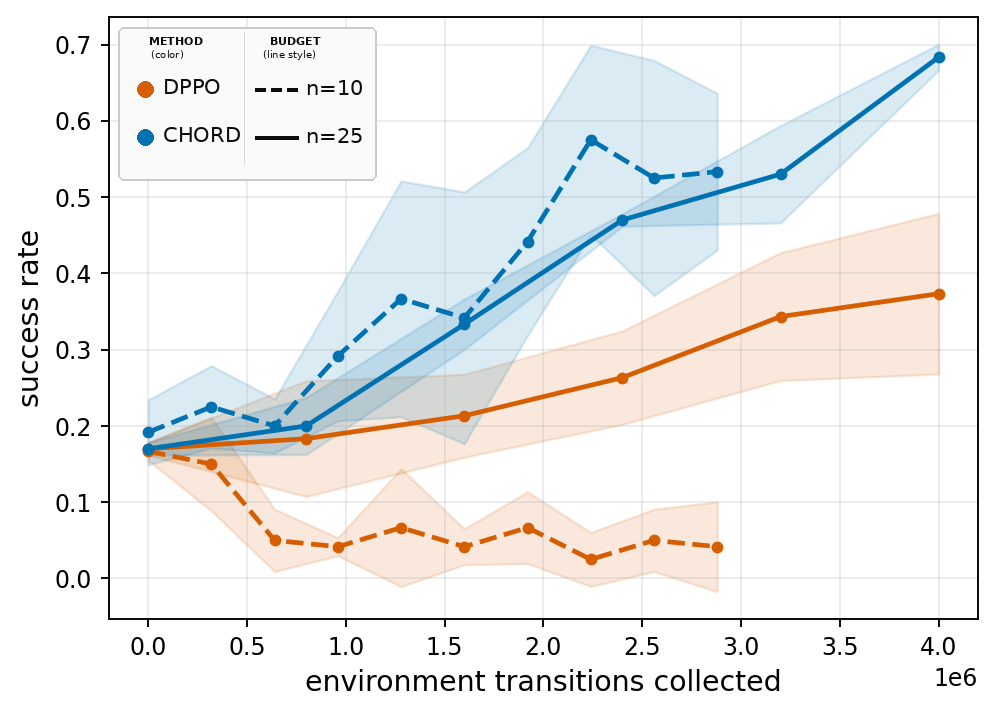}
\caption{\textbf{Sample efficiency in environment steps.} Success vs.\ total
environment transitions on \textsc{transport} (3 seeds, mean$\pm$std). CHORD
at $n{=}10$ surpasses DPPO at $n{=}25$ while consuming $28\%$ fewer
transitions; DPPO at $n{=}10$ never leaves the floor.}
\label{ext:fig:envsteps}
\end{figure}

\begin{figure}[t]
\centering
\includegraphics[width=\columnwidth]{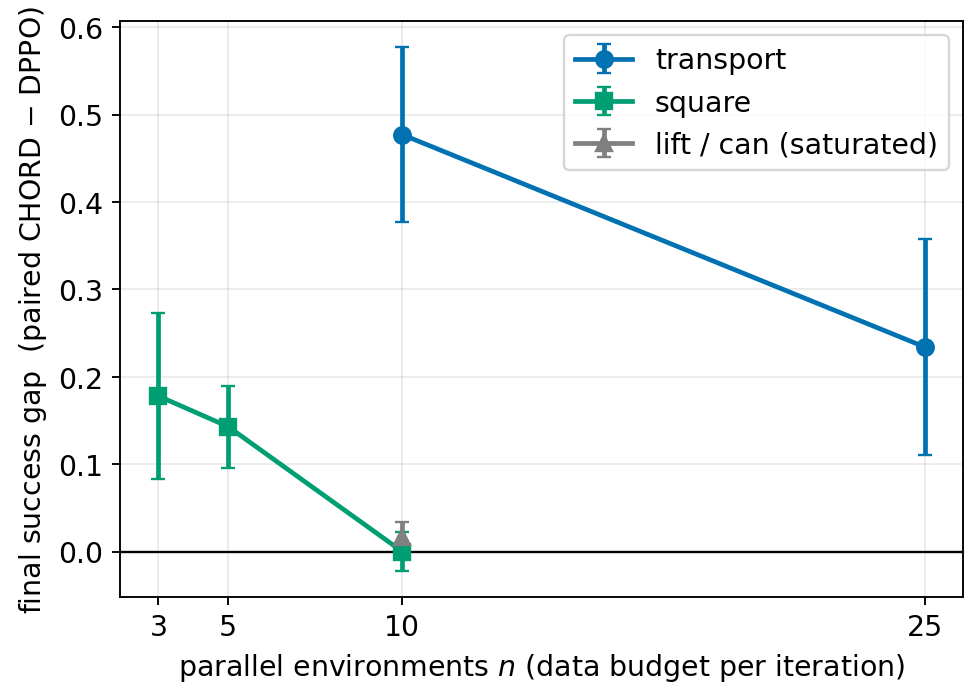}
\caption{\textbf{The win scales with data scarcity (P2, observed
qualitatively).} Final paired
CHORD$-$DPPO success gap vs.\ the per-iteration data budget $n$, per task
(error bars: SD, ddof $1$, of the per-seed paired differences; the two methods share seed IDs). The gap is largest at the smallest
budgets, shrinks monotonically as data grows, and is zero on saturated
tasks, qualitatively consistent with the scarcity prediction (P2); this is
not a quantitative test of the gradient-MSE cap of
Proposition~\ref{ext:prop:bv}.}
\label{ext:fig:gapscaling}
\end{figure}

\paragraph{Environment sample efficiency.}
Replotting training against interaction rather than iterations makes the
practical effect explicit (Fig.~\ref{ext:fig:envsteps}). CHORD with ten
environments reaches $0.53$ within $2.9$ million transitions. DPPO with 25
environments consumes $4.0$ million transitions yet reaches only $0.37$;
DPPO with ten remains at the floor. In this comparison, replay substitutes
optimization over existing chains for additional simulation. Across sparse
tasks (Fig.~\ref{ext:fig:gapscaling}), the gain
narrows monotonically with the data budget, as predicted qualitatively by the
$\sigma^2/N$ ceiling on removable estimator variance. Dense locomotion warns
against interpreting environment count alone as $N$: informative dense
rewards may already reduce on-policy estimator variance.


\paragraph{High-drift failure controls.}
On naive D3IL, KL crosses $\tau$ before permanent collapse; capped CHORD
recovers. Removing the cap at $H{=}4$ yields $84.4\pm13.8$ versus
$97.9\pm4.0$, while $H{=}8$ overwhelms the cap and collapses to $4.6\pm6.5$.
These controls suggest that stopping limits update aggressiveness but not
staleness; hence the default $H{=}4$.

\begin{figure*}[t]
\centering
\includegraphics[width=0.85\textwidth]{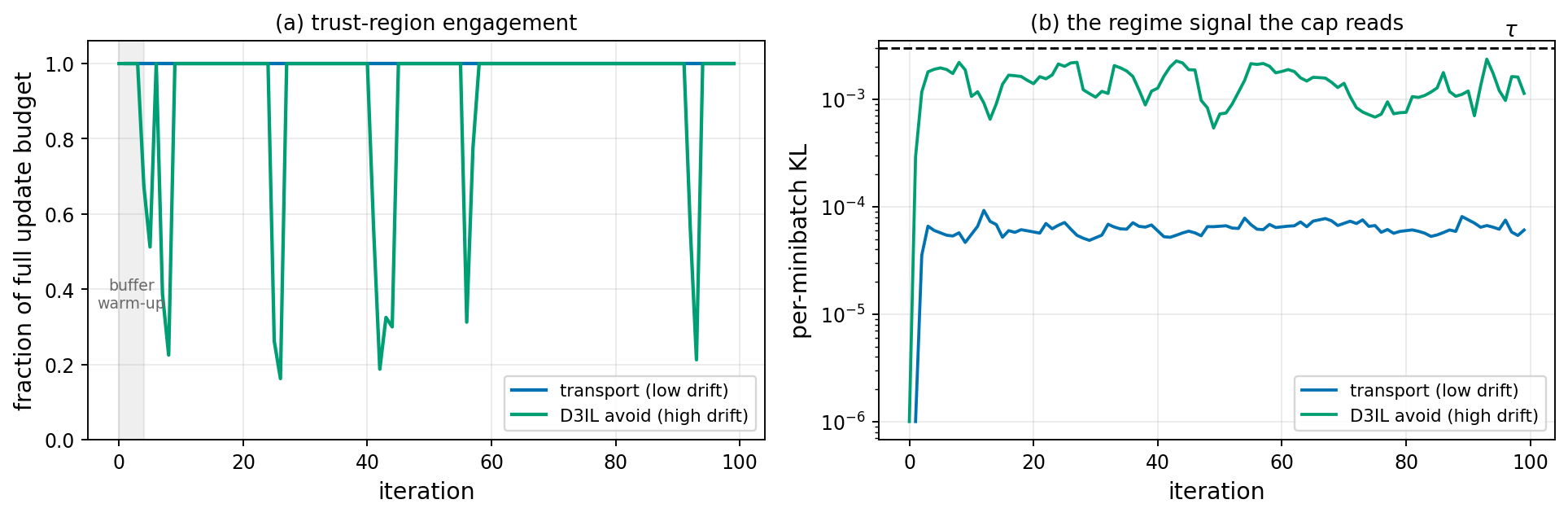}
\caption{\textbf{The trust region adaptively sets the update budget.}
\emph{(a)} Fraction of the full update budget executed per iteration; the
shaded region is the buffer warm-up, where the buffer holds fewer than $H$
slices. After warm-up, the trust region never binds on \textsc{transport}
(fraction $1.0$, so CHORD gets the full replay benefit) and cuts the budget to
$0.2$--$0.5$ at the unstable D3IL iterations. \emph{(b)} The per-minibatch KL
the trust region reads: \textsc{transport} concentrates $50\times$ below
$\tau$; D3IL rides at $\tau$. Both traces are the implemented,
dimension-normalized statistic, the quantity the algorithm thresholds;
absolute levels are not chain-KL-commensurate across tasks with different $M$
(Remark~\ref{ext:rem:meanratio}). A single threshold covers both regimes without tuning.}
\label{ext:fig:passes}
\end{figure*}

Figure~\ref{ext:fig:passes} shows when the gate acts. After buffer warm-up, all passes execute on \textsc{transport}. During unstable D3IL iterations, only 20--50\% of the planned budget executes. The gate can shorten an update even when old chains remain in the buffer.

\paragraph{Computation.}
CHORD adds no environment steps or value-estimation rollouts and takes
$1.24\times$ DPPO wall-clock on \textsc{transport}. With task, hardware, and
steps matched, rollout-based OGPO costs $185$ ms/transition versus CHORD's
$8.6$ ms because it samples 32 trajectories and trains ten critics; differing
policies make this a compute-only comparison.

\paragraph{Limitations.}
CHORD's strongest evidence is in sparse manipulation; dense locomotion shows
no resolved benefit. Five-seed extensions are outcome-aware (the pre-registered replication
has since replicated all three cells). The probe cannot separate variance
reduction from diversity or regularization; $H{=}4$ is not always optimal, and
empirical KL cannot certify worst-state drift.

\section{Conclusion}
CHORD reuses denoising chains without extra interaction. It yields large mean
gains in scarce sparse-manipulation cells; locomotion remains unresolved.
Diagnostics support a variance--staleness tradeoff; mechanism isolation
and KL calibration are open questions.

\bibliographystyle{aaai2027}
\bibliography{references}
\clearpage
\appendix
\section*{Technical supplement}
\section{Background: DPPO}
A diffusion policy generates an action chunk $a = z_0$ by denoising from Gaussian
noise $z_K$ through a learned reverse chain
$z_K \!\to\! z_{K-1} \!\to\! \cdots \!\to\! z_0$, each step
$z_{k-1}\sim \mathcal{N}(\mu_\theta(z_k,s,k), \sigma_k^2)$ conditioned on the
observation $s$. DPPO treats each denoising step as an action in an inner MDP:
the environment return $R$ is assigned to the terminal $z_0$, a critic
$V_\phi(s)$ is trained with GAE to produce an advantage $A$, and PPO is applied to
the per-step transition log-probabilities
$\log \pi_\theta(z_{k-1}\mid z_k, s)$. Each iteration collects $n{\times}T$
environment steps with $n$ parallel environments, runs a few PPO epochs over the
freshly collected chains, and discards them. The clipped objective uses an
exponentially interpolated per-denoising-step clip schedule and clips advantages
by quantiles. We build directly on the official DPPO implementation and change
the data an update sees and two staleness corrections applied to it
(re-baselined advantages and a KL early stop).

\section{Method: CHORD}
\subsection{Chain-held off-policy replay}
CHORD maintains a FIFO buffer $\mathcal{B}$ of the last $H$ iterations. When
iteration $t$ collects chains, it stores for every sample the tuple
\begin{multline*}
e = \big(s,\; z_{0:K},\; R,\; V_{\text{birth}},\; A_{\text{birth}},\\
\{\log\pi_{\text{beh}}(z_{k-1}\!\mid z_k,s)\}_{k},\; t_{\text{birth}}\big),
\end{multline*}
i.e., the observation, full denoising chain, Monte-Carlo return, the critic value
and advantage \emph{at collection time}, the per-chain-step behavior
log-probabilities, and the birth iteration. The update then runs PPO over
$\bigcup_{t'=t-H+1}^{t}\mathcal{B}_{t'}$, which is $H{\times}$ as many chain
transitions as on-policy DPPO, with two corrections for staleness.

\paragraph{Re-baselined advantage.}
Because the critic $V_\phi$ improves over iterations, a stored $A_{\text{birth}}$
computed against an old baseline becomes \emph{stale}: it is centered on an
outdated value estimate, which inflates variance
(Proposition~\ref{ext:prop:baseline}) and degrades the clipped update's credit;
the measured birth-vs-re-baselined sign agreement decays with age
(Fig.~\ref{ext:fig:agespectrum}). CHORD recomputes the baseline
with the \emph{current} critic in a single forward pass:
\begin{equation}
A_{\text{stale}} = \big(R - V_{\phi,\text{now}}(s)\big)\cdot \lambda^{\,t-t_{\text{birth}}},
\label{ext:eq:rebaseline}
\end{equation}
where the stored target $R$ is fixed at collection time and $\lambda$ is an
optional age-decay ($\lambda{=}1$ throughout unless stated); in the
implementation $R$ is the birth-time GAE-$\lambda$ target, Appendix scoping
note (iii). This
corrects the baseline component of advantage staleness, namely the component
that is recomputable without any
rollouts; that is the difference from rollout-based $Q$ estimation.
Fig.~\ref{ext:fig:agespectrum} tracks only this recomputable baseline-drift
component; the stored target's frozen residual staleness (Appendix scoping
note (iii)) is a separate component, uncorrected and unobserved.

\paragraph{Stored behavior ratio.}
For each replayed chain, the stored per-step behavior log-probabilities serve
as PPO's ``old'' log-probabilities: the behavior policy is never
re-approximated or re-evaluated for replayed data. The ratio itself is DPPO's
dimension-normalized (geometric-mean) form
$\tilde r = \exp\big(\overline{\log\pi_\theta} - \overline{\log\pi_{\text{beh}}}\big)$,
inherited unchanged from on-policy DPPO
(Remark~\ref{ext:rem:meanratio}); it reduces to DPPO's own ratio at age $0$. The
hard log-probability clamp bounds the raw ratio, and the PPO clip removes
the active improving-direction contribution from the surrogate as usual
(Lemma~\ref{ext:lem:clip}).

\paragraph{Why advantage reuse is valid.}
Empirically, $R - V_{\text{now}}(s)$ remains a useful advantage estimate
under the moderate measured drift of our runs; we have no ground-truth
calibration of this estimate, and the end-to-end ablation
(Table~\ref{ext:tab:ablation}) is its support. Only the baseline component is
recomputable in a single critic pass, and Eq.~\ref{ext:eq:rebaseline} corrects
it; the stored target's residual staleness is uncorrected and controlled
only through the drift itself (Appendix scoping note (iii)). This one-pass
correction is what lets CHORD avoid OGPO's per-sample rollout
$Q$-estimation.

\subsection{The drift-dependent bias--variance tradeoff}
Replay trades \emph{variance} for \emph{bias}. Concatenating $H$ iterations
multiplies the effective batch by $H$, reducing policy-gradient variance
$\propto 1/N$ (Fig.~\ref{ext:fig:variance}). The bias is the off-policyness of stored
chains, which grows with the policy drift accumulated since collection,
summarized by the per-iteration KL $\delta$ between successive policies. We
formalize this in the next section (bias $\propto$ age $\times\sqrt\delta$,
optimal depth $H^\star \propto (N\delta)^{-1/3}$); the qualitative picture:
\begin{itemize}
\item \textbf{Low drift} (sparse reward, tiny per-iteration KL): bias is
negligible, variance reduction dominates, so $H^\star$ is large.
\item \textbf{High drift} (dense/shaped reward, large per-iteration KL): stale
chains point in stale directions, so $H^\star$ is small; large $H$ overshoots.
\end{itemize}
The Experiments section reports both regimes.

\subsection{An adaptive KL trust region}
Naively replaying $H$ iterations with unchanged PPO epochs performs $H{\times}$
more gradient steps per env-step. On fast-improving (high-drift) tasks this
over-optimizes past the optimum and can collapse the policy. A fixed matched
budget, which scales epochs down by $H$, equalizes gradient steps and,
consistent
with the variance-reduction hypothesis, already retains most of the
scarce-regime win ($0.075 \to 0.41$ on \textsc{transport}, $3$-seed cells), but leaves
headroom. We instead cap each iteration's update by a KL trust region:
PPO passes stop once the measured policy KL exceeds $\tau$ ($\tau{=}0.003$). This
budget adapts on its own: on low-drift tasks the per-iteration KL stays far below
$\tau$, so the trust region never triggers and CHORD gets the full replay
benefit; on high-drift tasks it engages after one or two passes and damps the
update so it does not overshoot. The result is a single fixed configuration
($H{=}4$, $\tau{=}0.003$, re-baseline on) that transfers across regimes with
no per-task tuning and no detected degradation in any completed cell. An explicit reward-trend detector we tried was \emph{worse},
because it loosened exactly when the policy was declining; the KL trust
region is therefore the empirically effective adaptive component among those we tried.

\begin{algorithm}[t]
\caption{CHORD update (one iteration $t$)}
\label{ext:alg:chord}
\begin{algorithmic}[1]
\STATE Collect $n$ chains; store tuples $e$ (obs, chain, $R$, $V_{\text{birth}}$,
       $A_{\text{birth}}$, behavior log-probs, $t$) into FIFO buffer $\mathcal{B}$ (depth $H$).
\STATE $\mathcal{D} \leftarrow \bigcup_{t'=t-H+1}^{t}\mathcal{B}_{t'}$
\FOR{PPO epoch $= 1,2,\dots$}
  \FOR{minibatch in $\mathcal{D}$}
    \STATE $A_{\text{stale}} \leftarrow (R - V_{\phi}(s))\,\lambda^{t-t_{\text{birth}}}$ \COMMENT{one critic pass}
    \STATE ratio $r \leftarrow \exp(\log\pi_\theta - \log\pi_{\text{beh}})$
    \STATE PPO clipped loss with $A_{\text{stale}}$, $r$; update $\theta,\phi$
  \ENDFOR
  \STATE \textbf{if} measured $\mathrm{KL} > \tau$ \textbf{then break} \COMMENT{trust region}
\ENDFOR
\end{algorithmic}
\end{algorithm}

\section{Theoretical Analysis}
\label{ext:sec:theory}
We formalize when and why chain replay helps. The analysis treats a single
iteration's gradient estimator, conditional on the realized policy sequence
(standard in RL theory; the feedback of updates onto drift is what the trust
region controls empirically). Its role is to \emph{motivate and predict}, not
to validate the implemented code: the theorems concern the ideal exact-IS
estimator \eqref{ext:eq:est}, and the implemented update differs from it in three
declared ways, namely dimension normalization (Appendix scoping note (iv),
Lemma~\ref{ext:lem:temper}), PPO clipping (Lemma~\ref{ext:lem:clip}), and the
birth-time GAE target (Appendix scoping note (iii)). We bound each gap
where provable and measure it where not
(Table~\ref{ext:tab:diag}). All proofs are in the Technical Appendix.

\begin{figure}[t]
\centering
\includegraphics[width=\columnwidth]{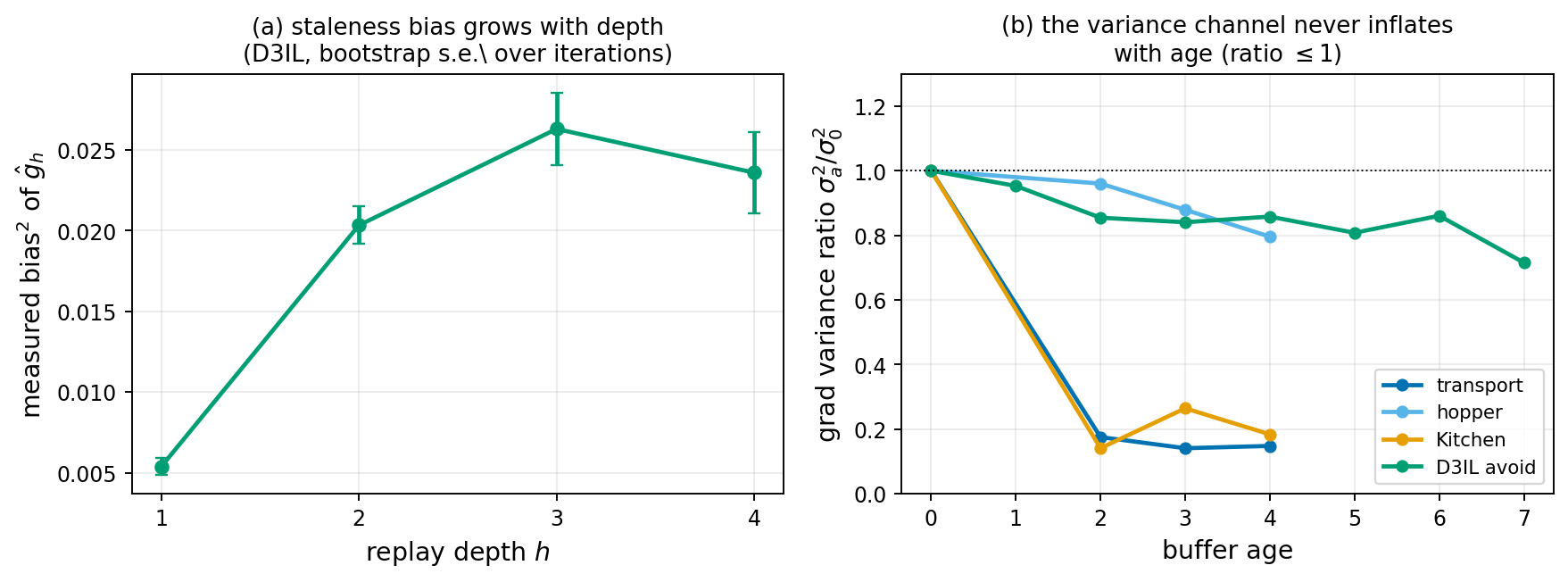}
\caption{\textbf{Measured degradation travels through the staleness
channel; the variance channel stays flat.}
\emph{(a)} The squared deviation of the replayed gradient from the fresh
on-policy gradient grows with replay depth $h$ on high-drift D3IL
(bootstrap s.e.\ over training iterations). The fresh gradient is itself a
noisy estimate, so we read the \emph{growth with $h$} (noise floor: the
$h{=}1$ point) as the trend of the staleness channel of
Lemma~\ref{ext:lem:bias}, not as a calibrated bias estimate.
\emph{(b)} Per-age gradient variance never exceeds the fresh slice's
($\sigma_a^2/\sigma_0^2 \le 1$ in all four domains), consistent with the
measured $\mathbb{E}[\tilde w^2] \le 1.014$ on the implemented
(dimension-normalized) scale. The implemented update's measured degradation
is thus in the staleness channel, not the variance channel, so the
$\sigma^2/(NH)$ variance term of Proposition~\ref{ext:prop:bv} is a valid
upper bound. On the summed true-ratio scale the same logs give
$\mathbb{E}[w^2]$ up to ${\sim}42$, which is precisely why the implementation,
inherited from DPPO, never applies summed-scale weights
(Remark~\ref{ext:rem:meanratio}).}
\label{ext:fig:biasvar}
\end{figure}

\paragraph{Scope of claims.}
Three claim classes recur below; we tag statements (P)/(M)/(H) rather than
restating the caveats at each use.
\emph{(P) Proven:} theorems about the ideal exact-IS estimator
\eqref{ext:eq:est} under the stated idealizations (exact stored-behavior ratio,
no clipping, Monte-Carlo return targets; equal-variance, independent slices
where noted); they provide no guarantees for the implemented code.
\emph{(M) Measured:} instrumented diagnostics of the implementation
(Table~\ref{ext:tab:diag}; Figs.~\ref{ext:fig:biasvar}, \ref{ext:fig:variance},
\ref{ext:fig:agespectrum}): single-seed probes, descriptive, no cross-seed
uncertainty.
\emph{(H) Hypothesized:} variance reduction as the leading mechanism
hypothesis; the completed replay/trust-region factorial attributes the
gain to replay (see Ablations), but controls separating variance reduction
from data diversity, regularization, and optimization effects remain open.
Readers who want only the guarantees can read the informal statements and
Table~\ref{ext:tab:bridge}; the formal statements bind only under their stated
idealizations.

\paragraph{Setup.}
Let $\pi_t$ denote the policy after iteration $t$ and
$d_t$ its (discounted) state-visitation distribution. Iteration $t{-}a$
contributed a slice $\mathcal{D}_{t-a}$ of $N$ i.i.d.\ samples
$(s, a, R)$ with $s \sim d_{t-a}$, $a \sim \pi_{t-a}(\cdot\mid s)$, and $R$ the
Monte-Carlo return, $\mathbb{E}[R \mid s,a] = Q^{\pi_{t-a}}(s,a)$. CHORD's
update at iteration $t$ averages the (importance-weighted) policy gradient over
the $H$ most recent slices; for analysis we consider the exact-IS form of the
estimator on slice $a$,
\begin{equation}
\hat g_{t,a} \;=\; \frac{1}{N}\!\!\sum_{(s,a,R)\in\mathcal{D}_{t-a}}\!\!
w(s,a)\, \nabla_\theta \log \pi_t(a\mid s)\,\big(R - b(s)\big),
\label{ext:eq:est}
\end{equation}
with $w = \pi_t(a\mid s)/\pi_{t-a}(a\mid s)$ the stored-behavior ratio
(computable exactly in CHORD because per-chain-step behavior log-probabilities
are stored) and $b(s)$ a baseline. The on-policy target is
$g_t = \mathbb{E}_{s\sim d_t, a\sim\pi_t}[\nabla_\theta \log\pi_t \, A^{\pi_t}(s,a)]$.
Write $D_{TV}^{\max}(\pi,\pi') = \sup_s \mathrm{TV}\big(\pi(\cdot|s), \pi'(\cdot|s)\big)$.
The analysis idealizes the implementation in four declared ways
(chain-as-one-action; no clipping; Monte-Carlo returns instead of the
birth-time GAE target; exact instead of dimension-normalized ratios).
Table~\ref{ext:tab:bridge} maps each result to its idealizations and to where
each gap is bounded or measured; the scoping notes (i)--(iv) at the start
of the Technical Appendix state the four notes precisely. No theorem in
this paper is a guarantee about the implemented update; implemented-estimator
claims are measured (class M).

\begin{assumption}[Bounded per-iteration drift]
\label{ext:as:drift}
$\mathrm{KL}\big(\pi_{j+1}(\cdot|s)\,\|\,\pi_j(\cdot|s)\big) \le \delta$ for all
$s$ and all $j$ in the replay window. The KL trust region \emph{targets} this
condition but does not verify it: the statistic it thresholds at $\tau$ is
an uncalibrated empirical proxy for $\delta$, related to it only through
four unclosed gaps.
\emph{(0) Aggregation:} the implemented $k_3$ statistic is a mixed-age,
per-transition average of dimension-normalized per-step divergences
(per-step $\mathrm{KL}/M^2$ to leading order, Remark~\ref{ext:rem:meanratio});
converting it to this assumption's full-chain, adjacent-policy, all-state
$\delta$ would require closing a step-summation factor, the age mixture,
and an endpoint-versus-adjacent gap, and we claim no such conversion.
\emph{(1)} The minibatch KL-estimator error.
\emph{(2)} One overshoot step (the pass that first exceeds $\tau$ is kept).
\emph{(3)} The gap between minibatch-average and $\sup_s$ KL.
Our results are therefore stated conditional on the drift event, with the
measured per-iteration statistic reported as the empirical proxy. That
statistic concentrates at $6\times10^{-5}$ on \textsc{transport} and
$1.4\times10^{-3}$ on D3IL, both below $\tau = 3\times 10^{-3}$; these and
all cross-task drift comparisons in this paper are on the implemented
scale, the scale the algorithm thresholds, since chain-scale
conversions carry task-dependent factors $M^2$.
\end{assumption}

\begin{assumption}[Regularity]
\label{ext:as:reg}
Rewards are bounded, $|r|\le R_{\max}$; scores are bounded,
$\|\nabla_\theta \log \pi_t\| \le G$; advantages are bounded, $|A^{\pi}|\le A_{\max}$;
importance ratios are bounded, $w \le \bar w$ (enforced in practice by the
hard log-probability clamps; the PPO clip bounds only the improving-direction
weight, Lemma~\ref{ext:lem:clip}).
\end{assumption}

\begin{lemma}[Staleness bias grows linearly in age]
\label{ext:lem:bias}
Under Assumptions~\ref{ext:as:drift}--\ref{ext:as:reg}, with $b(s)$ arbitrary,
\begin{gather*}
\big\| \mathbb{E}[\hat g_{t,a}] - g_t \big\| \;\le\; \kappa\, a \sqrt{\delta/2},\\
\kappa := 2 G\!\left(\frac{\gamma A_{\max}}{1-\gamma}
+ \frac{2\gamma R_{\max}}{(1-\gamma)^2}\right)\!.
\end{gather*}
The two contributions are (i) the state-distribution shift
$d_{t-a}\!\to d_t$ and (ii) the return staleness
$Q^{\pi_{t-a}}\!\to Q^{\pi_t}$; both are $O(a\sqrt{\delta})$ by a telescoping
total-variation argument and Pinsker's inequality.
\end{lemma}

\noindent\emph{Informally: for the idealized estimator, replayed data
misleads by at most (buffer age) $\times \sqrt{\text{per-iteration drift}}$;
staleness bias is linear in age.}

\begin{proposition}[Bias--variance tradeoff and optimal depth]
\label{ext:prop:bv}
Let $\hat g_H = \frac1H \sum_{a=0}^{H-1} \hat g_{t,a}$ with per-sample variance
$\sigma_a^2$ on the age-$a$ slice and slices independent given the policy
sequence, an additional idealization, since conditioning on the realized
sequence does not by itself imply cross-slice independence. Then
\[
\mathrm{MSE}(\hat g_H) \;\le\; \frac{1}{H^2}\sum_{a=0}^{H-1}\frac{\sigma_a^2}{N}
\;+\; \frac{\kappa^2 \delta}{8}\,(H-1)^2 .
\]
If $\sigma_a \approx \sigma$ (age-independent variance), the bound becomes
$\frac{\sigma^2}{NH} + \frac{\kappa^2\delta}{8}(H-1)^2$ and, treating $H$ as
continuous, is minimized at
\[
H^\star \;\approx\; \max\!\Big\{1,\;
\Big(\tfrac{4\sigma^2}{N \kappa^2 \delta}\Big)^{\!1/3}\Big\}
\;\;\propto\;\; (N\delta)^{-1/3}.
\]
Whether $\sigma_a \approx \sigma$ holds is a measurable question, and we
measure it rather than assume it (class M). The importance-weighting
channel is negligible in our runs: the implementation's
(dimension-normalized) ratios give $\mathbb{E}[\tilde w^2] \le 1.014$ even
in the worst case across all tasks and ages (D3IL, $H{=}8$, age $7$, the
regime that collapses), and Lemma~\ref{ext:lem:lograt} converts this to the
per-coordinate drift scale (Remark~\ref{ext:rem:meanratio}). The measured
per-age \emph{gradient} variance, the quantity that actually enters
Proposition~\ref{ext:prop:bv}, never exceeds the fresh slice's
(Fig.~\ref{ext:fig:biasvar}b). We therefore use the cubic $H^\star$ as an
empirically supported approximation rather than a theorem. Likewise $N$
counts environment steps, and within-slice trajectory correlation deflates
the effective $N$; if that factor is common across ages, which is plausible
but unverified, it rescales $\sigma^2$ without changing the $H^\star$ shape
(Fig.~\ref{ext:fig:variance} measures the realized trend). In all regimes we
run, including the ones where replay fails, the failure travels
through the \emph{bias} channel, not the importance-weighting variance
channel (Corollary~\ref{ext:cor:asym} proves this asymmetry for the IS
channel).
\end{proposition}

\noindent\emph{Informally: for the idealized estimator, replaying $H$
slices cuts noise like $1/H$ while squared staleness bias grows like
$(H{-}1)^2$; the best depth shrinks as drift or data grows.}

Proposition~\ref{ext:prop:bv} makes two falsifiable predictions.
\textbf{(P1) The drift flips the optimal depth:} on low-drift tasks
($\delta \to 0$) $H^\star$ is large and deeper replay is predicted to keep
helping; on high-drift tasks $H^\star \to 1$ and deep replay hurts. This is
exactly the observed flip: \textsc{transport}
($\delta \approx 6\times10^{-5}$) improves through $H{=}8$ ($H{=}8$ ties
$H{=}4$ within noise), while D3IL ($\delta \approx 1.4\times10^{-3}$
capped, $\sim\!10^{-2}$ uncapped) collapses at $H{=}8$. The cubic law
predicts $H^\star$ falls with $\delta$ at fixed $(\sigma,\kappa,N)$. Across
tasks those constants are \emph{not} matched ($N$ alone differs by $16\times$,
$10{\times}400$ vs.\ $10{\times}25$ chunks per iteration, and enters at
the same $-1/3$ power as $\delta$), so we claim only the \emph{ordering},
which is what the data shows: $H^\star \ge 8$ on \textsc{transport} vs.\
$H^\star \in [2,4]$ on D3IL (naive $H{=}4$ already unstable). We report this
as a consistency check rather than a quantitative validation, since the
observed optima are coarse. The check reads $\delta$ on the implemented
(dimension-normalized) scale, the scale the trust region thresholds and
the one that empirically sorts all four domains
(Fig.~\ref{ext:fig:agespectrum}); we make no chain-scale cross-task claim.
Indeed, applying only the $M^2$ dimension correction would \emph{invert} the
cross-task ordering ($112^2 \cdot 6{\times}10^{-5} \approx 0.75$ vs.\
$8^2 \cdot 1.4{\times}10^{-3} \approx 0.09$), so the sorting power of the
raw statistic is an empirical regularity of the implemented update, not a
validation of the chain-scale law (Remark~\ref{ext:rem:meanratio}).
\textbf{(P2) The win is a scarce-regime phenomenon:} the maximal benefit of
replay over on-policy ($H{=}1$) is bounded by the variance it can remove;
under Proposition~\ref{ext:prop:bv}'s equal-variance, independent-slice
approximation,
\[
\mathrm{MSE}(\hat g_1) - \mathrm{MSE}(\hat g_{H})
\;\le\; \frac{\sigma^2}{N}\Big(1 - \frac1H\Big) \;\le\; \frac{\sigma^2}{N},
\]
which \emph{shrinks as data grows}. This is qualitatively consistent with the
observed gap narrowing
from $+0.48$ ($n{=}10$) to $+0.23$ ($n{=}25$), and $H^\star \propto N^{-1/3}$.
Beyond the two tasks the theory was developed on, we \emph{pre-registered}
P1- and P2-style predictions for two further domains (Franka Kitchen and Gym
locomotion) from short drift probes alone, before the full runs; the
Experiments section reports the outcomes.

\begin{proposition}[Re-baselining is unbiased and variance-optimal]
\label{ext:prop:baseline}
For \emph{any} measurable baseline $b(s)$, the estimator \eqref{ext:eq:est} has the
same expectation (the baseline term vanishes even on stale slices, because the
exact action-IS weight restores $\mathbb{E}_{a\sim\pi_t}[\nabla\log\pi_t]=0$).
Among baselines, the excess variance of $b$ over the per-state optimum
$b^\star(s)$ is
\[
\mathrm{Var}(b) - \mathrm{Var}(b^\star)
= \tfrac1N\,\mathbb{E}_s\big[\rho(s)\,\big(b(s)-b^\star(s)\big)^2\big],
\]
with $\rho(s) = \mathbb{E}_a[w^2 \|\nabla\log\pi_t\|^2 \mid s] \ge 0$
(where $\rho(s) > 0$ the per-state optimum is unique; where $\rho(s) = 0$
the baseline does not affect the variance and $b^\star$ may be set
arbitrarily), and
$b^\star \approx V^{\pi_t}$ when the score norm is uncorrelated with the
return. Replacing the stale $V_{\text{birth}}$ (an old estimate of
$V^{\pi_{t-a}}$) with $V_{\phi,\text{now}}$ (the current estimate of
$V^{\pi_t}$) therefore reduces variance when the critic drift dominates the
current critic's distance to $b^\star$, at the cost of one forward pass and
no bias for the ideal estimator. Corollary~\ref{ext:cor:rebasegain} gives the
sufficient condition; its constants ($b^\star$, $\rho$) are not estimated
in our runs, so the support for the design choice is empirical (removing
re-baselining costs $0.10$ success on \textsc{transport},
Table~\ref{ext:tab:ablation}).
\end{proposition}

\noindent\emph{Informally: with exact importance weights, re-baselining on
the current critic never biases the idealized estimator, and it reduces
variance once critic drift dominates.}

\begin{lemma}[Clipped-estimator gap]
\label{ext:lem:clip}
PPO's pessimistic surrogate $\max(-wA, -\mathrm{clip}(w,1{\pm}\epsilon)A)$
has gradient equal to the unclipped estimator \eqref{ext:eq:est} off the
one-sided clip set
$C = \{w > 1{+}\epsilon, A > 0\} \cup \{w < 1{-}\epsilon, A < 0\}$ and zero
on it. Hence
\begin{align*}
\big\|\mathbb{E}[\hat g^{\text{PPO}}_{t,a}] - \mathbb{E}[\hat g_{t,a}]\big\|
&\;\le\; G\, A_{\max}\, \mathbb{E}\big[\,w\,\mathbf{1}_C\,\big] \\
&\;\le\; G\, A_{\max}\big(\mathbb{E}|w - \mathrm{clip}(w)| \\
&\qquad\quad + (1{+}\epsilon)\,\mathbb{P}(C)\big),
\end{align*}
both factors directly measurable per age (note the clip does \emph{not}
bound the ratio for $A < 0$; the hard log-probability clamp does,
Assumption~\ref{ext:as:reg}). Measured: clip mass $\le 0.002$ and
$\mathbb{E}|w-\mathrm{clip}(w)| \le 10^{-4}$ on \textsc{transport} (all
ages); D3IL reaches clip mass $0.16$--$0.18$ at age $3$. The gap is thus
negligible exactly where deep replay is used, and non-negligible exactly in
the high-drift regime where replay already fails through bias.
\end{lemma}

\noindent\emph{Informally: PPO clipping perturbs the idealized gradient by
at most two directly measurable factors, clip mass and clipped-ratio
excess, which we measure per age.}

\begin{corollary}[Conditional bias bound at a nominal drift level]
\label{ext:cor:tr}
Fix any nominal chain-scale drift level $\delta_0$. On the event that
Assumption~\ref{ext:as:drift} holds with $\delta \le \delta_0$, the
staleness bias of the oldest slice is capped at
$\kappa (H{-}1)\sqrt{\delta_0/2}$, that of the averaged update
$\hat g_H$ at $\kappa (H{-}1)\sqrt{\delta_0/2}/2$, and
$H^\star \ge (4\sigma^2 / N\kappa^2\delta_0)^{1/3}$ (the $H^\star$
clause under Proposition~\ref{ext:prop:bv}'s equal-variance,
independent-slice approximation).
The implemented trust region thresholds only the uncalibrated $k_3$ proxy;
we claim \emph{no} conversion from it to a specific $\delta_0$ and hence no
verification of Assumption~\ref{ext:as:drift} at any level (gaps (0)--(3):
Assumption~\ref{ext:as:drift}; Table~\ref{ext:tab:bridge}). What the algorithm demonstrably
does is \emph{empirical}. On tasks where the thresholded statistic
concentrates far below $\tau$ it is inactive; measured on \textsc{transport},
the update budget is never cut, so CHORD retains the full replay benefit.
Where the statistic rides at $\tau$ it truncates the excess passes; measured
on D3IL, the budget drops to $0.2$--$0.5$ at exactly the unstable iterations.
\end{corollary}

\noindent\emph{Informally: if drift is below a nominal level, the bias cap
scales with that level; the algorithm's threshold is an uncalibrated proxy
for that condition.}

\begin{proposition}[Replay surrogate improvement bound]
\label{ext:prop:improve}
Let $q_a \ge 0$, $\sum_{a=0}^{H-1} q_a = 1$ be slice weights and define the
ideal replay surrogate
\[
L_H(\theta) = \sum_{a=0}^{H-1} q_a\,
\mathbb{E}_{s \sim d_{t-a},\, c \sim \pi_{t-a}}\!\big[\rho_\theta(c\,|\,s)\,
A^{\pi_t}(s, c)\big],
\]
with $\rho_\theta = \pi_\theta(c|s)/\pi_{t-a}(c|s)$ and $c$ the full denoising
chain. Then for any candidate $\theta$,
\begin{align*}
 J(\pi_\theta) - J(\pi_t) \ge {} & (1-\gamma)^{-1} L_H(\theta) \\
&- C_\pi\, \mathrm{KL}_{\max}(\pi_\theta \| \pi_t)/2 \\
&- C_s \sum_{a} q_a\, a \sqrt{\delta/2}
\;-\; \varepsilon_A \;-\; \varepsilon_{\mathrm{clip}},
\end{align*}
with $C_\pi = \frac{4\gamma A_{\max}}{(1-\gamma)^2}$,
$C_s = \frac{2\gamma A_{\max}}{(1-\gamma)^2}$,
$\varepsilon_A = (1-\gamma)^{-1}\bar w \sum_a q_a\,
\mathbb{E}\,|\hat A - A^{\pi_t}|$ the advantage-estimation error
(GAE/critic), and
$\varepsilon_{\mathrm{clip}} \le (1-\gamma)^{-1} A_{\max}\,
\mathbb{E}\,|\rho_\theta - \mathrm{clip}(\rho_\theta)|$ the clipping gap.
In words: \emph{one CHORD update improves the true objective by at least the
replay surrogate it maximizes, minus a policy-shift penalty, a staleness
penalty, and the standard advantage/clipping estimation gaps} (idealizations
and proxies: Table~\ref{ext:tab:bridge}). We claim no
guarantee for the full SGD loop; this bounds what a single surrogate step can
lose to replay staleness.
\end{proposition}

\noindent\emph{Informally: for the idealized surrogate, one update gains at
least what it maximizes, minus penalties for policy shift, staleness, and
standard estimation error.}

\begin{remark}[Clip and trust region play different roles]
The hard log-probability clamp bounds the \emph{per-sample} ratio (the
$\bar w$ in Assumption~\ref{ext:as:reg}), and the PPO clip removes the active
improving-direction contribution from the surrogate (Lemma~\ref{ext:lem:clip});
the trust region thresholds the \emph{aggregate per-iteration} drift
statistic (an uncalibrated proxy for the $\delta$ of Lemma~\ref{ext:lem:bias};
Assumption~\ref{ext:as:drift}). Neither subsumes the other: our failed-fix
experiments
(masking far-off-policy samples, loosening $\tau$) show that controlling the
ratio alone does not prevent the overshoot collapse.
\end{remark}

\begin{remark}[Cost]
Per iteration, CHORD adds $(H{-}1)\times$ gradient compute and $H$ critic
forward passes, and \emph{zero} environment or denoising simulation. A
rollout-based off-policy $Q$ estimate costs $N_{\text{group}} \times K$
denoising network evaluations per buffer state per update; CHORD's re-baseline
costs one critic evaluation per stored sample, a factor
$N_{\text{group}}K$ reduction in the value-estimation budget.
\end{remark}

\paragraph{Extended theory (appendix).}
Exploiting the Gaussian structure of the denoising chain, the extended
appendix proves: an \emph{exact} chain-KL decomposition
(Lemma~\ref{ext:lem:chainkl}); the Gaussian log-ratio law
(Lemma~\ref{ext:lem:lograt}), which derives, rather than measures, the
linear-in-age off-policyness and the flatness of the importance-weight second
moment, and yields the bias-first/variance-second asymmetry as a theorem in
the small-drift asymptotic
(Corollary~\ref{ext:cor:asym}); a $K$-free inner-occupancy bound
(Lemma~\ref{ext:lem:substep}); \emph{optimal age weights} via a water-filling
program, under which uniform weights ($\lambda{=}1$) are bound-optimal in the
low-drift regime and within $8.2\%$ of optimal everywhere, so we tune $H$ and
leave $\lambda = 1$ (Proposition~\ref{ext:prop:weights}, paralleling sample-reuse
programs for Gaussian PPO \citep{queeney2021geppo}); a sufficient
condition for re-baselining gain (Corollary~\ref{ext:cor:rebasegain}); a clipping-center lemma
quantifying the stale-proximal-policy concern
(Lemma~\ref{ext:lem:clipcenter}); tightness results showing that replay is
exactly free in bandits and that the linear-in-age bias rate is attained in
an explicit MDP
(Proposition~\ref{ext:prop:tight}); and a concentration bound for the
trust-region statistic, quantifying what a fresh-minibatch margin protocol
would certify (Proposition~\ref{ext:prop:conc}).

\begin{table*}[t]
\centering
\footnotesize
\caption{\textbf{What is proven, for what object, and where the gap to the
implemented code is bounded or measured.} Cells are telegraphic; the full
statements survive in the cited results, Assumption~\ref{ext:as:drift}, and the
Appendix scoping notes (i)--(iv).}
\label{ext:tab:bridge}
\begin{tabular}{@{}p{0.075\textwidth}p{0.23\textwidth}p{0.26\textwidth}p{0.34\textwidth}@{}}
\toprule
Result & Idealization it assumes & Implementation instead & Gap status \\
\midrule
Lemma~\ref{ext:lem:bias} & exact-IS ratio $w$; Monte-Carlo return; $\sup_s$ KL
drift $\delta$ & dimension-normalized clamped $\tilde w$; birth-time GAE
target; $k_3$ proxy & normalization bounded: Lemma~\ref{ext:lem:temper} (mean
2nd order; gradient 1st order, not relatively $M$-suppressed); GAE baseline
part measured (Fig.~\ref{ext:fig:agespectrum}), frozen part unobserved \\
\addlinespace
Prop.~\ref{ext:prop:bv} & equal-variance, independent slices & within-slice
correlation; subsampled inner transitions & $\sigma_a$ measured flat
(Fig.~\ref{ext:fig:biasvar}b); independence an idealization; cubic $H^\star$ an
empirically supported approximation \\
\addlinespace
Prop.~\ref{ext:prop:baseline} & exact-IS baseline cancellation; $\rho(s)>0$ &
$\mathbb{E}_q[\tilde w]\neq 1$ leaks the baseline & leakage bounded
(Lemma~\ref{ext:lem:temper}); gain condition unverified; ablation $0.10$
(Table~\ref{ext:tab:ablation}) \\
\addlinespace
Lemma~\ref{ext:lem:clip} & holds for the PPO min-form & --- & clip factors
measured per age (Table~\ref{ext:tab:diag}) \\
\addlinespace
Cor.~\ref{ext:cor:tr} & drift event at nominal $\delta_0$ & trust region
thresholds uncalibrated $k_3$ proxy; no conversion claimed & self-selection
measured (Figs.~\ref{ext:fig:dualaxis}--\ref{ext:fig:passes}); certification open \\
\addlinespace
Prop.~\ref{ext:prop:improve} & $\mathrm{KL}_{\max}$ policy-shift term &
monitored proxy does not certify it & staleness term at assumed $\delta$ \\
\bottomrule
\end{tabular}
\end{table*}

\section{Extended experiments}
\begin{figure}[t]
\centering
\includegraphics[width=\columnwidth]{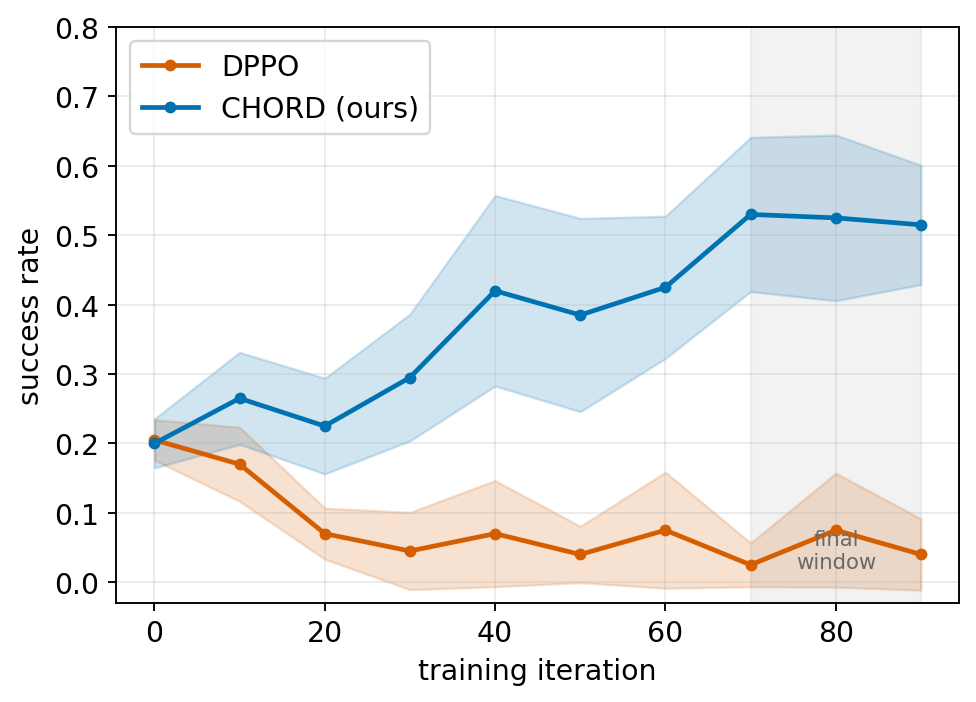}
\caption{\textbf{Replaying the denoising chain rescues the scarce regime.}
On robomimic \textsc{transport} with only $n{=}10$
parallel environments, on-policy DPPO collapses ($0.05$ final-window success)
while CHORD, which replays the denoising chain off-policy with zero extra
environment interaction, recovers to $0.52$. Bands: mean$\pm$std over five
seeds per method, with matched seed IDs across methods; Table~\ref{ext:tab:main} uses five for
both. The shaded region marks the final evaluation window used in
Table~\ref{ext:tab:main}.}
\label{ext:fig:curve}
\end{figure}
\label{ext:sec:exp}
\paragraph{Setup.}
We use the official DPPO codebase and pretrained checkpoints, and change
only what an update trains on and its two staleness corrections
(re-baselined advantages, KL early stop). Domains: (i) \textbf{robomimic} \citep{mandlekar2021robomimic}
state-based \textsc{lift}, \textsc{can}, \textsc{square}, \textsc{transport}
(sparse success reward); (ii) \textbf{D3IL \textsc{avoiding}}
\citep{jia2024d3il}, a 2D obstacle-avoidance task with three difficulty modes
(m1--m3), reward in $[0,100]$; (iii) \textbf{Franka Kitchen} (staged sparse
reward, subtasks completed $0$--$4$) with the \textsc{complete},
\textsc{mixed}, and \textsc{partial} demonstration sets at $n{=}40$, plus a
scarce \textsc{complete} $n{=}10$ cell; (iv) \textbf{Gym locomotion}
(\textsc{hopper}, \textsc{walker2d}, \textsc{halfcheetah}; episode return).
Unless noted, robomimic and D3IL use $n{=}10$ parallel environments (the
scarce regime); D3IL and the scarce \textsc{transport} and \textsc{square} cells
run $100$ fine-tuning iterations, \textsc{lift}, \textsc{can}, and \textsc{square}
at $n{=}10$ run $80$, and \textsc{transport} at $n{=}25$ runs $60$. We report
mean$\pm$std over seeds $\{42,43,44\}$; $\pm$ is the population standard deviation
over seeds (ddof $0$). Final-window success is the mean of a run's last three
evaluation points (robomimic evaluates every $10$ iterations),
each evaluation covering all episodes of one rollout of the task's $n$
parallel environments; the frozen pretrained checkpoint, a no-update
control shared by all methods, scores $0.17$ on \textsc{transport}.
Per-run Hydra configs, per-seed evaluation series, and code accompany the
code and data supplement. CHORD
uses one fixed configuration everywhere ($H{=}4$, $\tau{=}0.003$,
re-baseline on), with no per-task tuning. All runs are on a single GB10
(unified-memory Blackwell) machine: NVIDIA GB10 GPU, 20-core Arm Cortex-X925,
$119$\,GB unified memory, Ubuntu 24.04.3 LTS (kernel 6.14, aarch64),
Python 3.10.20, PyTorch 2.12.1 (CUDA 13.0), Gymnasium 0.29.1, Gym 0.22.0,
MuJoCo 2.3.7, robomimic 0.5.0, Hydra 1.3.2, and NumPy 2.2.6.

\paragraph{Statistical reporting.}
One convention holds throughout. All methods use the same seed IDs, so every comparison
is paired and we treat the paired analysis as primary: one-sided exact sign tests
on the count of positive per-seed differences, Holm-corrected across
cells; per-seed values are in the Appendix (Table~\ref{ext:tab:perseed}).
Unpaired exact Mann--Whitney appears only as a labeled sensitivity check,
since it treats seeds as independent draws, which the shared IDs do not
justify as primary. Five-seed cells are \emph{exploratory}: seeds $45$--$46$
were launched after the three-seed results (seeds $42$--$44$) were known,
making the extension outcome-aware. The independent confirmatory
replication (fresh seeds $47$--$54$, eight pairs per cell, $48$
runs, count-based paired sign test primary, protocol frozen before any run
started; Appendix) completed and \emph{replicated all three cells at every
pre-specified tier}: transport $n{=}10$, $8$/$8$ pairs positive, sign test
$p{=}0.0039$ (Holm $0.012$), paired mean $+0.418$, $95\%$ CI
$[+0.32, +0.51]$; square $n{=}5$, $8$/$8$, $p{=}0.0039$ (Holm $0.012$),
$+0.148$ $[+0.10, +0.20]$; square $n{=}3$, $7$/$8$, $p{=}0.035$ (Holm
$0.035$), $+0.177$ $[+0.07, +0.29]$. Every cell is statistically
replicated: each CI lower
bound exceeds the pre-registered margin, and the analysis was produced by
the frozen, hash-pinned script with no post-hoc choices.

\subsection{Main results}
Table~\ref{ext:tab:main} collects all main comparisons: the four robomimic tasks
at $n{=}10$ against DPPO and the $Q$-based diffusion-RL baselines (DIPO,
IDQL), the scarce-regime cells (\textsc{transport} $n{=}25$; \textsc{square}
$n{=}5,3$), the D3IL \textsc{avoiding} modes, and the pre-registered Franka
Kitchen and locomotion cells. Four observations structure the section.

\textbf{(1) Recovery in the scarce regime (headline).} On \textsc{transport}
$n{=}10$, DPPO collapses to $0.05$ and both $Q$-based methods collapse to
$0.00$; CHORD recovers to $0.52$ (paired per-seed improvement $+0.477$,
$95\%$ CI $[0.35, 0.60]$, positive on all five seeds)\footnote{Conventions as in \emph{Statistical reporting} (Setup). Paired
primary: all $15$ per-seed differences positive across the three tested
cells; one-sided exact sign test (count-based) $p = 1/32 = 0.031$ per
cell, Holm across cells $0.094$; per-cell significant, not familywise.
Sensitivity (unpaired one-sided exact Mann--Whitney): $U{=}25, 23.5, 23$;
$p = 0.004, 0.012, 0.016$; Holm $0.012, 0.024, 0.024$. Five-seed cells
exploratory; the frozen confirmatory replication on fresh seeds completed
and replicated all three cells at every pre-specified tier (Statistical
reporting; Appendix).}. The baselines are not straw men: they
reach $0.96$--$0.98$ on \textsc{lift} and DIPO reaches $0.58$ on \textsc{can}.
But they fall off the difficulty cliff \emph{earlier} than on-policy DPPO: the fix for the scarce regime is not ``add a $Q$-critic''
but ``reuse the on-policy chains you already have.'' A modern off-policy
baseline behaves consistently: DSRL \citep{wagenmaker2025dsrl}, which runs
SAC in the frozen policy's initial-noise space, stays at $0.00$--$0.09$
evaluation success on \textsc{transport} under the identical sparse protocol
throughout $3.2$M transitions and ends at $0.00$ (single seed, $158$
evaluations); CHORD reaches $0.52$ within $2.9$M. DPPO's own
replay-regression baseline DAWR likewise collapses under this protocol
($0.17 \to 0.000$, three seeds; Related Work). Where DPPO already
succeeds (\textsc{lift}, \textsc{can}, \textsc{square} at $n{=}10$; all D3IL
modes), CHORD shows no statistically resolved difference (equivalence not
tested).

\textbf{(2) A second positive task: \textsc{square} under data scarcity.}
Shrinking \textsc{square} from $n{=}10$ to $n{=}5$ and $n{=}3$ environments
degrades DPPO from $0.64$ to $0.51$ and $0.38$; CHORD retains $0.66$ and
$0.56$: paired per-seed improvements of $+0.143$ ($95\%$ CI $[0.09, 0.20]$)
and $+0.178$ ($[0.06, 0.30]$), positive on all five seeds in both cells
(tests in the footnote above). The win is
not a \textsc{transport}-specific rescue.

\textbf{(3) The win is sample-efficiency-specific.} If CHORD's gain were
generic it would persist as data grows; instead it narrows:
\textsc{transport}'s $+0.48$ at $n{=}10$ shrinks to $+0.23$ at $n{=}25$,
qualitatively consistent with the broad scarcity prediction (P2). This is
not a quantitative validation of the gradient-MSE cap, which bounds
estimator MSE, not final success.

\textbf{(4) A pre-registered win on Franka Kitchen.} Kitchen and locomotion
entered the paper \emph{after} the theory and configuration were frozen; we
pre-registered the theory's predictions before the full runs, from short
drift probes alone. The predictions: Kitchen's drift is low
(Fig.~\ref{ext:fig:agespectrum}), so $H{=}4$ replay should show no degradation;
CHORD should match or beat DPPO at $n{=}40$, winning where pretraining
leaves headroom; and the gap should \emph{widen} in the scarce
\textsc{complete} $n{=}10$ cell. The completed cells are qualitatively consistent with the pre-registered
predictions: \textsc{complete} at $n{=}40$ ties at the ceiling ($4.00$ vs.\
$4.00$ of $4$ subtasks), \textsc{partial} is a win in the mean ($3.03 \to 3.66$; two of three seeds reach the ceiling),
and the scarce \textsc{complete} $n{=}10$ cell is the paper's largest effect
($2.02 \to 4.00$): the collapse-and-recovery pattern of
\textsc{transport}, reproduced in a third domain on schedule. The
\textsc{mixed} cell completed as a statistical tie ($3.32$ vs $3.33$, high
seed variance). Two locomotion cells are complete: \textsc{hopper}
($2923 \to 2738$) and \textsc{walker2d} ($3699 \to 3519$). Both are
dense-reward and data-rich ($n{=}40$), the regime where the $\sigma^2/N$
cap predicts little replay headroom, and both show no statistically resolved
difference at $3$ seeds, with slightly negative point estimates ($5$ of $6$
paired differences negative; neither gap exceeds the
descriptive bold threshold). \textsc{halfcheetah} completed with
the same signature ($5008 \to 4836$; all three paired differences
negative). The scarce
\textsc{hopper} $n{=}8$ cell, the locomotion analogue of the pre-registered
win condition, completed as a tie ($2586 \pm 148$ vs $2600 \pm 23$): the
sparse-domain scarce-regime win did \emph{not} reproduce in dense
locomotion. This is consistent with the $\sigma^2/N$ cap read at face
value, because dense rewards keep gradient variance low even at $n{=}8$, so
the removable variance is small; but we flag it plainly as a boundary of
the phenomenon: the large scarce-regime gains in this paper are specific to
sparse-reward manipulation (\textsc{transport}, \textsc{square}, Kitchen),
and CHORD's dense-locomotion point estimates are consistently slightly
negative.

\paragraph{A modern on-policy flow baseline collapses in the same scarce
cell.}
We ran ReinFlow \citep{zhang2025reinflow} on Kitchen-\textsc{complete} at
$n{=}10$ under the identical protocol ($301$ iterations, same evaluation
cadence and simulator; the environment layer was ported from the DPPO
codebase so both methods run the same Kitchen build), using its official
code, its authors' hyperparameters, and their released rectified-flow state
checkpoint. That checkpoint starts \emph{stronger} than the DPPO
counterpart: $3.7$ of $4$ subtasks at iteration $0$. Scarce fine-tuning
destroys it: two of three seeds collapse to $0.00$ within about $40$
iterations and never recover, and the third falls to $0$ before partially
recovering to $1.9$. The final window is $0.54 \pm 0.77$, versus $2.02$
for DPPO and $4.00$ for CHORD. The policy class (rectified flow, $4$
denoising steps) and the starting checkpoint both differ from ours, so we
read this as evidence about the regime rather than a like-for-like
ranking: discard-after-update fine-tuning can degrade catastrophically
from a near-ceiling start when data is scarce, and chain replay is what
removes that failure mode in our runs. Kitchen is the one domain with an
author-released state checkpoint; the corresponding robomimic releases are
vision-based, so no transport comparison was possible (details in the
supplementary notes).

\begin{table*}[t]
\centering
\small
\renewcommand{\arraystretch}{0.96}
\begin{tabular}{llcccc}
\toprule
& Task (regime) & DPPO & DIPO & IDQL & \textbf{CHORD (ours)} \\
\midrule
\multirow{4}{*}{\rotatebox[origin=c]{90}{\scriptsize\shortstack{robomimic\\$n{=}10$}}}
& \textsc{lift}      & $0.967 \pm 0.018$ & $0.961 \pm 0.032$ & $0.975 \pm 0.007$ & $0.983 \pm 0.007$ \\
& \textsc{can}       & $0.958 \pm 0.012$ & $0.581 \pm 0.055$ & $0.164 \pm 0.049$ & $0.958 \pm 0.012$ \\
& \textsc{square}    & $0.639 \pm 0.020$ & $0.183 \pm 0.024$ & $0.189 \pm 0.004$ & $0.639 \pm 0.037$ \\
& \textsc{transport} & $0.047 \pm 0.051$ & $0.000 \pm 0.000$ & $0.000 \pm 0.000$ & $\mathbf{0.523 \pm 0.089}$ \\
\midrule
\multirow{3}{*}{\rotatebox[origin=c]{90}{\scriptsize\shortstack{scarce\\regime}}}
& \textsc{transport} $n{=}25$ & $0.327 \pm 0.083$ & $0.002 \pm 0.002$ & $0.003 \pm 0.003$ & $\mathbf{0.561 \pm 0.021}$ \\
& \textsc{square} $n{=}5$     & $0.513 \pm 0.056$ & $0.278 \pm 0.082$ & $0.100 \pm 0.041$ & $\mathbf{0.657 \pm 0.073}$ \\
& \textsc{square} $n{=}3$     & $0.383 \pm 0.090$ & $0.278 \pm 0.060$ & $0.056 \pm 0.000$ & $\mathbf{0.561 \pm 0.057}$ \\
\midrule
\multirow{3}{*}{\rotatebox[origin=c]{90}{\scriptsize\shortstack{D3IL\\(0--100)}}}
& \textsc{avoid} m1 & $94.8 \pm 2.9$ & $30.6 \pm 5.0$ & $8.0 \pm 3.2$ & $97.9 \pm 4.0$ \\
& \textsc{avoid} m2 & $87.8 \pm 2.2$ & $39.1 \pm 2.7$ & $14.5 \pm 7.1$ & $93.8 \pm 6.2$ \\
& \textsc{avoid} m3 & $93.2 \pm 3.1$ & $37.8 \pm 12.9$ & $40.5 \pm 4.5$ & $91.1 \pm 1.6$ \\
\midrule
\multirow{4}{*}{\rotatebox[origin=c]{90}{\scriptsize\shortstack{Kitchen\\(0--4)}}}
& \textsc{complete}          & $4.00 \pm 0.00$ & $0.67 \pm 0.47$ & $0.00 \pm 0.00$ & $4.00 \pm 0.00$ \\
& \textsc{mixed}             & $3.32 \pm 0.48$ & $0.00 \pm 0.00$ & $0.01 \pm 0.01$ & $3.33 \pm 0.48$ \\
& \textsc{partial}           & $3.03 \pm 0.03$ & $0.33 \pm 0.47$ & $0.18 \pm 0.06$ & $\mathbf{3.66 \pm 0.48}$ \\
& \textsc{complete} $n{=}10$ & $2.02 \pm 0.03$ & $0.67 \pm 0.47$ & $0.00 \pm 0.00$ & $\mathbf{4.00 \pm 0.00}$ \\
\midrule
\multirow{4}{*}{\rotatebox[origin=c]{90}{\scriptsize\shortstack{locomotion\\(return)}}}
& \textsc{hopper}      & $2923 \pm 102$ & $2599 \pm 72$ & $3037 \pm 39$ & $2738 \pm 175$ \\
& \textsc{walker2d}    & $3699 \pm 180$ & $2944 \pm 141$ & $4144 \pm 94$ & $3519 \pm 41$ \\
& \textsc{halfcheetah} & $5008 \pm 25$ & $4916 \pm 129$ & $4684 \pm 39$ & $4836 \pm 36$ \\
& \textsc{hopper} $n{=}8$ & $2586 \pm 148$ & $2775 \pm 74$ & $2957 \pm 95$ & $2600 \pm 23$ \\
\bottomrule
\end{tabular}
\caption{\textbf{Main results: CHORD shows no statistically resolved
difference from DPPO where DPPO succeeds and
is the only method that learns \textsc{transport} at $n{=}10$}, where DPPO
collapses ($0.05$) and the $Q$-based diffusion-RL baselines collapse to zero
despite reaching $0.96$--$0.98$ on \textsc{lift}.
\emph{Units:} robomimic/scarce rows, success rate at $n$ parallel envs;
D3IL rows, episode reward $0$--$100$; Kitchen rows, subtasks completed
$0$--$4$; locomotion rows, episode return.
\emph{Seeds:} mean$\pm$std; five seeds on \textsc{transport}
$n{=}10$ and \textsc{square} $n{=}5,3$, three elsewhere.
\emph{Marks:} bold marks a CHORD-favoring gap whose magnitude exceeds the
quadrature of the two methods' seed standard deviations, a descriptive highlight
with no inferential interpretation (inference is confined to the tested cells:
footnote 1, Appendix); D3IL, Kitchen, and scarce-\textsc{hopper} baseline cells use
DIPO/IDQL configurations adapted from the authors' gym configurations
(actor architecture matched to each domain's pretrained checkpoint;
algorithm hyperparameters unchanged), since the codebase provides no tuned
configs for these domains. The Kitchen and locomotion cells were pre-registered before
running.}
\label{ext:tab:main}
\end{table*}

\subsection{Ablations}
\paragraph{Buffer depth $H$ (low-drift task).}
On \textsc{transport}, a low per-iteration-KL task, deeper replay helps:
$H{=}2 \to 0.308$, $H{=}4 \to 0.544$, $H{=}8 \to 0.569$, with $H{=}8$ tying
$H{=}4$ within noise (Table~\ref{ext:tab:ablation}). This is consistent with
variance reduction dominating at this drift level; the cells are $3$-seed
and there is no direct bias measurement.

\paragraph{Buffer depth $H$ (high-drift task).}
On D3IL \textsc{avoiding} m1 (high per-iteration KL) the tradeoff \emph{inverts}:
$H{=}4$ with the trust region is stable ($\approx 96$), but $H{=}8$
\emph{collapses} to $\approx 5$ even with the trust region: deep replay
overshoots on a fast-improving task. This drift-dependent flip of $H^\star$ is the
clearest evidence for the bias--variance account, and it is why the default
configuration uses the moderate $H{=}4$.

\paragraph{Re-baselining.}
Removing the critic re-baseline (Eq.~\ref{ext:eq:rebaseline}) drops \textsc{transport}
from $0.544$ to $0.439$: correcting value staleness with a single forward pass
matters.

\paragraph{Matched budget vs.\ trust region.}
Scaling PPO epochs down so CHORD's total gradient steps approximately match
DPPO still recovers most of the scarce-regime win
($0.075 \to 0.411 \pm 0.090$, $3$-seed cells). This favors replay's
variance reduction over extra gradient steps as the leading mechanism
hypothesis (class H): a matched budget alone cannot exclude data-diversity
or regularization effects. The completed $2{\times}2$ factorial
($H \in \{1,4\} \times$ trust region on/off, shared seeds $42$--$46$,
pre-specified completion analysis in the Appendix) isolates \emph{replay}
as the active component on \textsc{transport}: cell means
$0.047 / 0.045 / 0.528 / 0.523$ (H1-off / H1-on / H4-off / H4-on); replay
main effect $+0.48$, positive on $5$/$5$ seeds (pre-specified count-based
sign test, $p = 0.031$); trust-region main effect $-0.003$ and interaction
$-0.003$, both declared negligible under the pre-specified equivalence
rule ($90\%$ CIs $[-0.05, +0.05]$ and $[-0.09, +0.09]$, within
$\pm 0.10$). On this low-drift task the trust region is inert (its
statistic never crosses $\tau$), so the factorial attributes the gain to
replay; it does not by itself separate variance reduction from
data-diversity effects, which is why the mechanism remains class H.
The full trust-region-capped budget adds
the remainder ($0.544$) and prevents the high-drift overshoot on D3IL with
the same single configuration; whether a fixed matched budget would also
prevent the D3IL overshoot was not tested.

\paragraph{The ablations double as chain-adapted PPO-sample-reuse
baselines.}
Each classical reuse design, transplanted to the denoising chain, is an
ablation we already run: replay with \emph{birth} advantages (AMBER-style;
our no-re-baseline ablation) reaches $0.439$ vs $0.544$; fixed-budget reuse
(GePPO-style; matched budget) $0.411$; plain FIFO reuse with no trust
region matches CHORD on low-drift \textsc{transport} ($0.528$, five seeds;
the trust region is inert there) but is unstable on high-drift D3IL
(Table~\ref{ext:tab:d3il}). The chain-specific corrections are what separate
CHORD from a generic PPO-replay transplant.

\begin{table}[t]
\centering
\small
\begin{tabular}{lc}
\toprule
Configuration (\textsc{transport} $n{=}10$) & Success \\
\midrule
CHORD $H{=}2$                       & $0.308 \pm 0.058$ \\
CHORD $H{=}4$ (\textbf{default})    & $\mathbf{0.544 \pm 0.109}$ \\
CHORD $H{=}8$                       & $0.569 \pm 0.008$ \\
\midrule
CHORD $H{=}4$, no re-baseline       & $0.439 \pm 0.102$ \\
CHORD $H{=}4$, matched budget (ep2) & $0.411 \pm 0.090$ \\
\bottomrule
\end{tabular}
\caption{\textbf{Deeper replay helps on this low-drift task, re-baselining
helps, and a matched update budget already retains most of the win}
(consistent with the variance-reduction hypothesis); the
trust-region-capped full
budget adds the rest. Ablations on \textsc{transport} $n{=}10$ (success,
3~seeds).}
\label{ext:tab:ablation}
\end{table}

\subsection{Second domain: no detected degradation on D3IL}
With the trust region, CHORD shows no statistically resolved difference
from DPPO on any of the three modes of D3IL, a second, structurally
different, high-drift domain (Table~\ref{ext:tab:main}); this includes m3,
where CHORD's mean is lower ($91.1 \pm 1.6$ vs $93.2 \pm 3.1$, n.s.\ at 3
seeds).
We claim no detected degradation, not equivalence.
Two negative controls (Table~\ref{ext:tab:d3il}) sharpen the method: naive CHORD
\emph{without} the trust region is unstable on m1 (one seed degrades to $65$;
mean $84.4$ with high variance), and $H{=}8$ collapses ($\approx 5$) even with
the trust region. Both motivate the default $H{=}4$-with-trust-region design.

\begin{figure*}[t]
\centering
\includegraphics[width=0.88\textwidth]{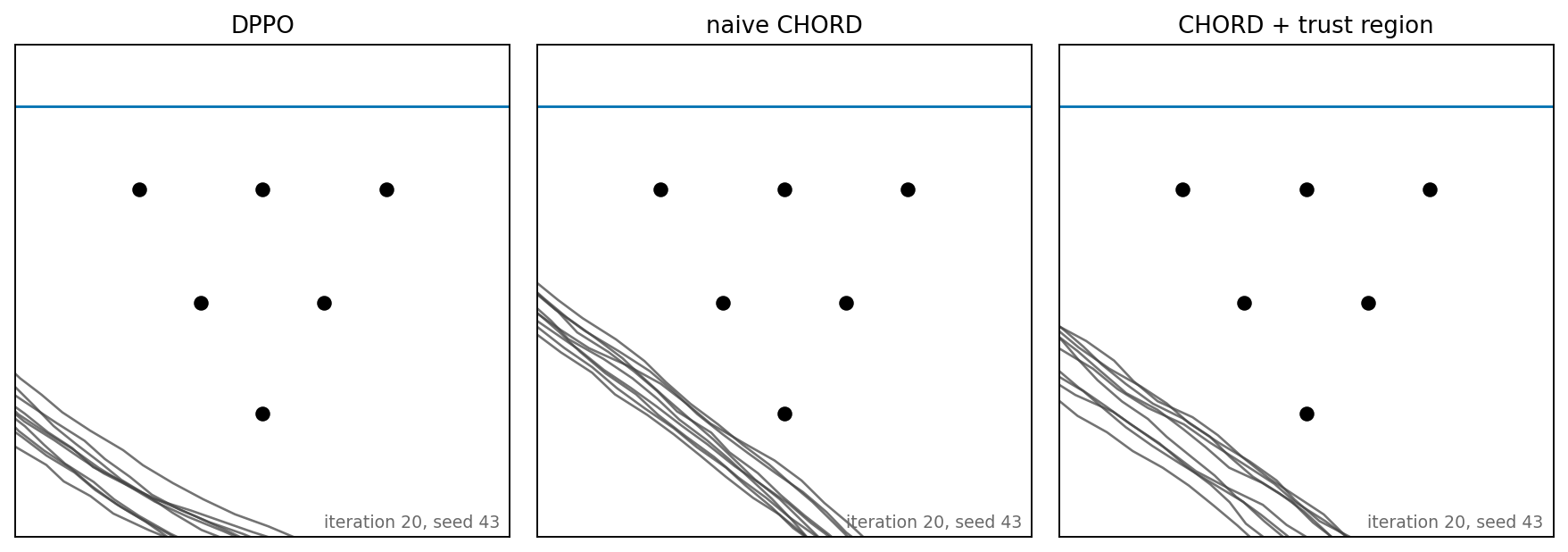}
\caption{\textbf{The spatial signature of overshoot (D3IL \textsc{avoiding},
iteration 20, seed 43).} Ten rollouts over the obstacle field at the same
training iteration. DPPO (\emph{left}) still fans over multiple corridors;
naive CHORD (\emph{center}) has already collapsed onto a single corridor:
the uncapped replay updates concentrate the policy earliest and, on this seed,
into a low-reward region it never escapes (Fig.~\ref{ext:fig:dualaxis});
CHORD with the trust region (\emph{right}) concentrates gradually and onto a
high-reward corridor. All methods eventually concentrate as they converge; the
failure mode is \emph{premature} concentration, which the trust region
prevents.}
\label{ext:fig:traj}
\end{figure*}

\begin{table}[t]
\centering
\footnotesize
\setlength{\tabcolsep}{3pt}
\begin{tabular}{@{}lc@{}}
\toprule
Negative control & \\
\quad (D3IL m1, reward $0$--$100$) & Final \\
\midrule
CHORD $H{=}4$, trust region (default)      & $97.9 {\pm} 4.0$ \\
CHORD $H{=}4$, \emph{no} trust region      & $84.4 {\pm} 13.8$ (unstable) \\
CHORD $H{=}8$, trust region                & $4.6 {\pm} 6.5$ (collapse) \\
\bottomrule
\end{tabular}
\caption{\textbf{Removing the trust region destabilizes replay, and
over-deepening the buffer collapses it even with the trust region}; this is
the behavior anticipated by the drift-dependent depth limit of
Proposition~\ref{ext:prop:bv}. Negative
controls on the high-drift D3IL m1 task (3 seeds).}
\label{ext:tab:d3il}
\end{table}

\subsection{Cost, measured against rollout-based off-policy RL}
CHORD trains on $H{\times}$ the data but adds \emph{zero} environment interaction
and only a single critic forward pass per stored sample. On \textsc{transport}
$n{=}10$ it costs $1.24\times$ DPPO's wall-clock (environment stepping dominates
and is identical for both).

To quantify the contrast with rollout-based off-policy diffusion RL, we ran
OGPO's official implementation on the same GPU, same task
(\textsc{transport}), and matched sparse-reward protocol and environment-step
budget. Its official configuration uses a $10$-critic ensemble updated
every environment step and group-based advantage estimation drawing
$32$ denoising trajectories of $10$ steps per state ($320$ policy-network
evaluations per update sample, versus CHORD's single critic forward pass).
Under that configuration,
OGPO's measured training cost is $185$\,ms per environment transition, versus
CHORD's $8.6$\,ms: a $21\times$ wall-clock gap at matched budget on identical
hardware, i.e., about $165$ GPU-hours per seed where CHORD needs $8$. We
therefore do not report a head-to-head success comparison: it would in any
case be confounded by policy class (flow vs.\ DDPM), simulator version, and
initialization protocol (OGPO pretrains its own BC policy, clipped to $0.45$
success by its recipe; CHORD fine-tunes the public DPPO checkpoint starting
at $0.17$). OGPO's published results on its own setup remain the reference
for its final performance. CHORD's claim is orthogonal: it occupies the
lightweight end of the compute axis ($21\times$ lower training cost per
transition at matched budget), at $1.24\times$ the cost of on-policy DPPO;
we make no matched-conditions performance claim against OGPO.

\section{Additional D3IL training traces}
\begin{figure*}[t]
\centering
\includegraphics[width=0.92\textwidth]{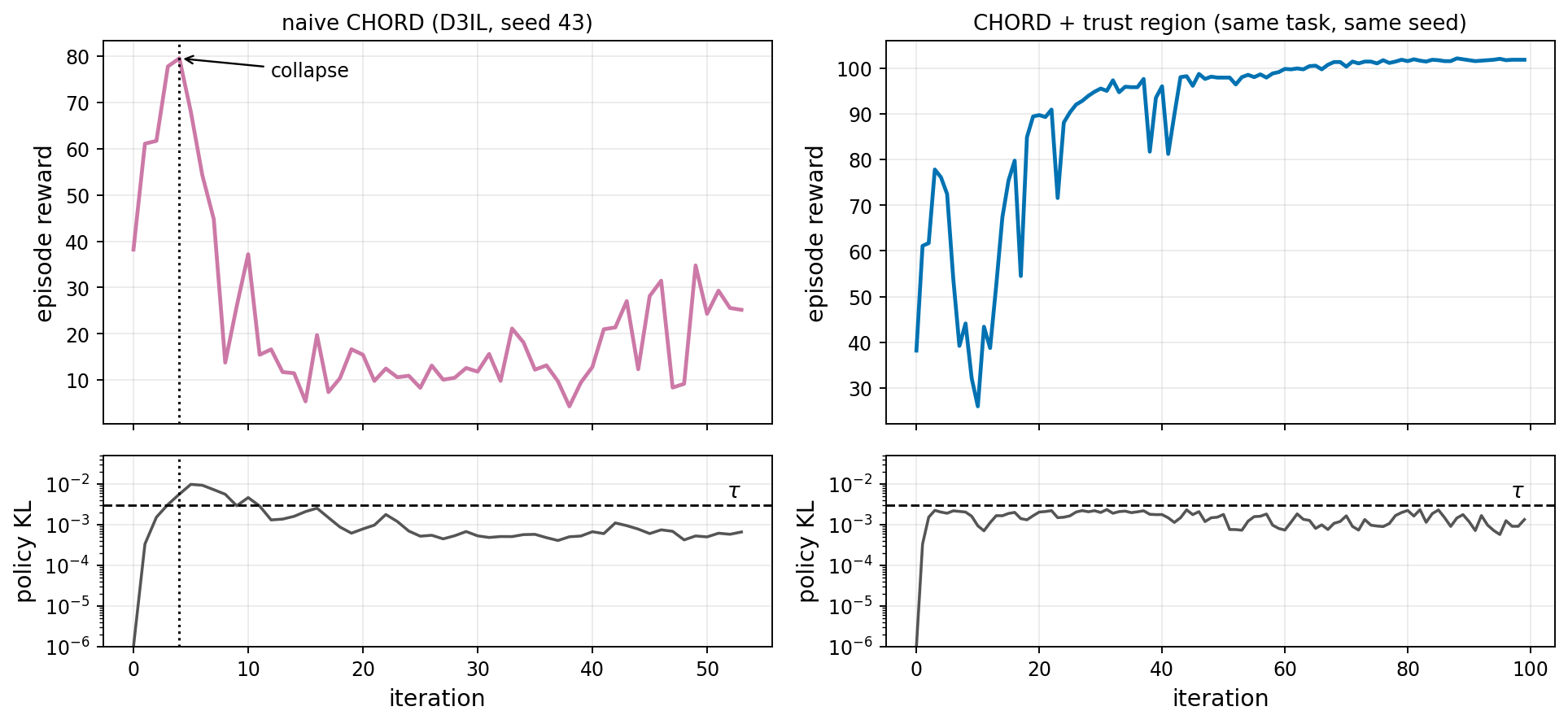}
\caption{\textbf{The KL signal is the collapse precursor, and the trust region
acts on it.} Episode reward (top row) and per-minibatch policy KL (bottom row,
log scale) on D3IL \textsc{avoiding}, same seed. \emph{Left:} naive CHORD's KL
crosses $\tau$ (dashed) at exactly the reward peak (dotted line); the policy
then collapses permanently. \emph{Right:} with the trust region the KL is
clamped at $\tau$, the early dip is transient, and the run converges to reward
$\approx 100$. On \textsc{transport} the same signal never approaches $\tau$
($6\times10^{-5}$, Fig.~\ref{ext:fig:passes}b): the buffer stays on-policy and
deep replay shows no measured instability.}
\label{ext:fig:dualaxis}
\end{figure*}
Figure~\ref{ext:fig:dualaxis} follows reward and the monitored KL statistic through training on the same seed. The update-budget comparison across domains appears in Fig.~\ref{ext:fig:passes}.

\section{Technical Appendix: Proofs}

\subsection*{Scoping notes: from the analyzed estimator to the
implementation}
\label{ext:app:scoping}
Four scoping notes relate the analyzed estimator \eqref{ext:eq:est} to the
implementation; Table~\ref{ext:tab:bridge} indexes where each gap is bounded
or measured.
\begin{enumerate}
\item[(i)] \emph{Chain as one action.} We analyze the
\emph{chain-as-one-action} view: $a$ is the executed action chunk and $w$
the full-chain likelihood ratio. The implementation subsamples inner-MDP
transitions $(s, z_k)$; their stale-slice occupancy shift is an additional
$O(a\sqrt{\delta})$ term absorbed into the constant. The implemented
objective also carries DPPO's per-step denoising discount and restricts
the ratio to the executed action tokens; both are identical at every age
including age $0$ (= DPPO), so they modify the shared surrogate, not the
replay gap we bound.
\item[(ii)] \emph{Clipping.} We analyze the unclipped exact-IS estimator.
Lemma~\ref{ext:lem:clip} bounds the gap to the clipped PPO estimator the
implementation uses, and we \emph{measure} that gap.
\item[(iii)] \emph{Return target.} The analysis takes $R$ as the
Monte-Carlo return; in the implementation $R$ is the GAE-$\lambda$ return
target computed at birth. It deviates from the analysis's $Q^{\pi_t}$
through (a) the age-growing staleness $Q^{\pi_{t-a}} \to Q^{\pi_t}$,
which is already channel (ii) of Lemma~\ref{ext:lem:bias}, and (b) the birth
critic's bootstrap error at downstream states, frozen at collection and
folded into $\varepsilon_A$ of Proposition~\ref{ext:prop:improve}. Channel
(b) is \emph{not} fully replay-independent: older slices carry earlier
critics' errors, and re-baselining does not refresh downstream
bootstraps. It is also not observable from stored quantities alone (the
birth-time and re-baselined advantages share the same frozen $R$);
quantifying it would require fresh current-policy rollouts per stored
state, which we did not run. The advantage-agreement panel of
Fig.~\ref{ext:fig:agespectrum} measures the baseline-drift component only.
\item[(iv)] \emph{Dimension-normalized ratio.} The implemented ratio is
$\tilde w = w^{1/M}$ with clamped log-probabilities
(Remark~\ref{ext:rem:meanratio}), and $\mathbb{E}_q[\tilde w] \neq 1$:
Lemma~\ref{ext:lem:bias}'s IS identity and Proposition~\ref{ext:prop:baseline}'s
baseline cancellation hold for the ideal estimator, not exactly for the
implemented one. Lemma~\ref{ext:lem:temper} computes two moments exactly for
the Gaussian step: the mean-ratio identity fails only at \emph{second}
order in drift ($|\mathbb{E}[\tilde w]-1| \le a^2\hat\delta_k/M$,
$G$-free), while the gradient-level baseline leakage is first order in
$a\sqrt{\hat\delta_k}$ and, in relative terms, \emph{not} suppressed by
$M$: the normalized ratio corrects only a $1/M$ fraction of the
distribution shift (Remark~\ref{ext:rem:temperscope}). This is why
implemented-estimator claims in this paper are \emph{measured} (class M)
rather than derived: per-age gradient variance and direction, ratio
second moments on both scales, clip mass, and the trust-region statistic.
\end{enumerate}

\subsection*{Proofs}

Throughout, fix iteration $t$ and age $a \le H{-}1$, and abbreviate
$\pi = \pi_t$, $\pi' = \pi_{t-a}$, $d = d_t$, $d' = d_{t-a}$. We use two
standard facts.

\paragraph{Fact 1 (state-visitation shift; \citealp{kakade2002approximately,achiam2017cpo}).}
For any two policies,
$\|d_{\pi'} - d_{\pi}\|_1 \le \frac{2\gamma}{1-\gamma}\, D_{TV}^{\max}(\pi',\pi)$.

\paragraph{Fact 2 (value perturbation).}
$|Q^{\pi'}(s,a) - Q^{\pi}(s,a)| \le \frac{4\gamma R_{\max}}{(1-\gamma)^2}\,
D_{TV}^{\max}(\pi',\pi)$ for all $(s,a)$.

\begin{proof}[Proof of Fact 2]
By the performance-difference lemma \citep{kakade2002approximately},
$V^{\pi'}(s) - V^{\pi}(s) = \frac{1}{1-\gamma}
\mathbb{E}_{\tilde s \sim d_{\pi',s}, \tilde a\sim\pi'}[A^{\pi}(\tilde s,\tilde a)]$,
where $d_{\pi',s}$ is the visitation distribution started at $s$. Since
$\mathbb{E}_{\tilde a\sim\pi}[A^\pi(\tilde s, \tilde a)] = 0$,
$|\mathbb{E}_{\tilde a\sim\pi'}[A^{\pi}]| =
|\mathbb{E}_{\tilde a\sim\pi'} - \mathbb{E}_{\tilde a\sim\pi}|[A^\pi]
\le 2 A^{\pi}_{\infty} D_{TV}^{\max}$ with
$A^\pi_\infty \le \frac{2 R_{\max}}{1-\gamma}$\,%
\footnote{$|A^\pi(s,a)| = |(r(s,a) - \mathbb{E}_{a\sim\pi} r) + \gamma\,
(\mathbb{E}_{s'|a} V^\pi - \mathbb{E}_{a,s'} V^\pi)| \le 2R_{\max}
+ \frac{2\gamma R_{\max}}{1-\gamma} = \frac{2 R_{\max}}{1-\gamma}$; the
action-dependent immediate reward contributes even at $\gamma = 0$.}.
Hence $|V^{\pi'} - V^{\pi}| \le \frac{4 R_{\max}}{(1-\gamma)^2}
D_{TV}^{\max}$, and
$|Q^{\pi'} - Q^{\pi}| = \gamma\, |\mathbb{E}_{s'}[V^{\pi'}(s') - V^{\pi}(s')]|$
obeys the same bound.
\end{proof}

\paragraph{Telescoping the drift.}
Total variation is a metric, so
$D_{TV}^{\max}(\pi_{t-a}, \pi_t) \le \sum_{j=t-a}^{t-1}
D_{TV}^{\max}(\pi_j, \pi_{j+1}) \le a\,\sqrt{\delta/2}$,
using Pinsker's inequality
$\mathrm{TV} \le \sqrt{\mathrm{KL}/2}$ and Assumption~\ref{ext:as:drift}.

\begin{proof}[Proof of Lemma~\ref{ext:lem:bias}]
With exact action-IS, for fixed $s$,
$\mathbb{E}_{a\sim\pi'}[w\,\nabla\log\pi\,(R - b(s))]
= \mathbb{E}_{a\sim\pi}[\nabla\log\pi\,(Q^{\pi'}(s,a) - b(s))]$,
and the baseline term vanishes since
$\mathbb{E}_{a\sim\pi}[\nabla\log\pi] = 0$. Hence
\[
\mathbb{E}[\hat g_{t,a}]
= \mathbb{E}_{s\sim d'}\,\mathbb{E}_{a\sim\pi}\big[\nabla\log\pi\; Q^{\pi'}(s,a)\big].
\]
Compare with $g_t = \mathbb{E}_{s\sim d}\,\mathbb{E}_{a\sim\pi}[\nabla\log\pi\, Q^{\pi}(s,a)]$
(again inserting the zero-mean baseline $V^{\pi}$ freely). Decompose the
difference into (i) replacing $Q^{\pi'}$ by $Q^{\pi}$ under $d'$, bounded by
$G \cdot \frac{4\gamma R_{\max}}{(1-\gamma)^2} D_{TV}^{\max}(\pi',\pi)$ by
Fact~2; and (ii) changing the state distribution $d' \to d$ for the bounded
integrand $f(s) = \mathbb{E}_{a\sim\pi}[\nabla\log\pi\, A^{\pi}]$,
$\|f\|_\infty \le G A_{\max}$, bounded by
$\|f\|_\infty \|d' - d\|_1 \le G A_{\max} \frac{2\gamma}{1-\gamma}
D_{TV}^{\max}(\pi',\pi)$ by Fact~1. Summing and inserting the telescoped
drift $D_{TV}^{\max}(\pi',\pi) \le a\sqrt{\delta/2}$ gives the claim with
$\kappa = 2G\big(\frac{\gamma A_{\max}}{1-\gamma}
+ \frac{2\gamma R_{\max}}{(1-\gamma)^2}\big)$.
\end{proof}

\begin{proof}[Proof of Proposition~\ref{ext:prop:bv}]
Bias: by Jensen and Lemma~\ref{ext:lem:bias},
$\|\mathbb{E}[\hat g_H] - g_t\| \le \frac1H \sum_{a=0}^{H-1} \kappa a
\sqrt{\delta/2} = \kappa\sqrt{\delta/2}\,\frac{H-1}{2}$.
Variance: slices are independent given the policy sequence and each
$\hat g_{t,a}$ averages $N$ i.i.d.\ terms of variance $\sigma_a^2$, so
$\mathrm{Var}(\hat g_H) = \frac{1}{H^2}\sum_a \frac{\sigma_a^2}{N}$. The MSE
bound is bias$^2$ + variance. Under $\sigma_a \approx \sigma$ this is
$\frac{\sigma^2}{NH} + \beta(H-1)^2$, $\beta = \kappa^2\delta/8$; minimizing,
$\phi'(H) = -\frac{\sigma^2}{NH^2} + 2\beta(H-1) = 0$ gives
$2\beta H^2 (H-1) = \sigma^2/N$; for $H \gg 1$,
$H^{\star3} \approx \frac{\sigma^2}{2\beta N} = \frac{4\sigma^2}{N\kappa^2\delta}$.
On the variance-inflation channel: on slice $a$ the single-sample second
moment is at most $\mathbb{E}_a[w^2]\,\sup\|\nabla\log\pi\,(R-b)\|^2$, so the
importance-weighting contribution to any age dependence of $\sigma_a$ is
controlled by $\mathbb{E}_a[w^2]$ (measured on the implemented scale as
$\mathbb{E}[\tilde w^2] \le 1.014$; the summed-scale second moment is larger,
Remark~\ref{ext:rem:meanratio}, but is never applied by the update). Other
sources of age dependence (state-distribution change, target staleness) are
not bounded by this argument and are instead measured directly via the
per-age gradient-variance diagnostic.
For (P2): $\mathrm{MSE}(\hat g_1) = \sigma^2/N$ (no bias at $a=0$), and
under the equal-variance, independent-slice approximation
$\mathrm{MSE}(\hat g_H) \ge \sigma^2/(NH)$ (this lower bound needs both:
unequal $\sigma_a$ or cross-slice covariance would change the $1/H$ factor,
though the weaker $\mathrm{MSE}(\hat g_1)$ cap $\sigma^2/N$ survives), so
the improvement is at most
$\frac{\sigma^2}{N}(1 - \frac1H)$.
\end{proof}

\begin{proof}[Proof of Lemma~\ref{ext:lem:clip}]
On $C^c$ the pessimistic surrogate's active branch is the unclipped term, so
the gradients agree; on $C$ the active branch is the clipped constant, whose
gradient vanishes. The integrand difference is therefore
$w\,\mathbf{1}_C\,\nabla\log\pi_t\,(R - b(s))$, bounded in norm by
$w\,\mathbf{1}_C\, G A_{\max}$; on $C$,
$w \le |w - \mathrm{clip}(w)| + (1{+}\epsilon)$. Take expectations and use
Jensen.
\end{proof}

\paragraph{Inner-MDP occupancy shift (scoping note (i)).}
The implementation samples inner transitions $(s, z_k) \to z_{k-1}$ from the
\emph{stored} chains, i.e., from the behavior chain occupancy
$\mu_{t-a}(s, z_k) = d_{t-a}(s)\, p_{\pi_{t-a}}(z_k \mid s)$, and applies the
per-step ratio $\pi_t(z_{k-1}|z_k,s)/\pi_{t-a}(z_{k-1}|z_k,s)$. Relative to
the chain-as-one-action analysis, the additional error is the shift of the
inner occupancy $p_{\pi_{t-a}}(z_k|s) \to p_{\pi_t}(z_k|s)$.
Lemma~\ref{ext:lem:substep} in the extended appendix bounds this shift by
$a\sqrt{\hat\delta/2}$ \emph{uniformly in $k$}, with \emph{no} factor of
the chain depth $K$, via the exact chain-KL decomposition
(Lemma~\ref{ext:lem:chainkl}): total-variation sub-additivity would cost a factor
$K$, whereas Pinsker applied once at the chain level costs only the square
root of the \emph{summed} per-step KLs. The term vanishes at age $0$, where
CHORD coincides with DPPO.

\begin{proof}[Proof of Proposition~\ref{ext:prop:baseline}]
Unbiasedness: shown in the proof of Lemma~\ref{ext:lem:bias}; for any $b(s)$ the
term $\mathbb{E}_{a\sim\pi'}[w\,\nabla\log\pi\,b(s)]
= b(s)\,\mathbb{E}_{a\sim\pi}[\nabla\log\pi] = 0$ pointwise in $s$, including
on stale slices.
Variance: for fixed $s$, writing $X = w\nabla\log\pi$ and $Y = R$,
$\mathrm{Var}_a\big(X(Y - b)\big)$ is a quadratic in $b$ with leading
coefficient $\mathbb{E}[\|X\|^2] = \rho(s) \ge 0$; where $\rho(s) > 0$ it
is minimized at
$b^\star(s) = \mathbb{E}[\|X\|^2 Y]/\mathbb{E}[\|X\|^2]$. The excess at any
$b$ is $\rho(s)(b - b^\star)^2$; averaging over $s$ and dividing by $N$ gives
the display. When $\|X\|^2$ and $Y$ are uncorrelated given $s$,
$b^\star(s) = \mathbb{E}_{a\sim\pi'}[w\ldots] \to
\mathbb{E}_{a\sim \pi_t}[Q^{\pi'}(s,a)] \approx V^{\pi_t}(s)$ up to the
$O(a\sqrt\delta)$ staleness of Fact~2.
\end{proof}

\begin{proof}[Proof of Proposition~\ref{ext:prop:improve}]
Define the on-policy surrogate
$L_t(\theta) = \mathbb{E}_{s\sim d_t}\,\mathbb{E}_{c\sim\pi_\theta}[A^{\pi_t}(s,c)]$
and note $L_H(\theta) = \sum_a q_a\, \mathbb{E}_{s\sim d_{t-a}}\,
\mathbb{E}_{c\sim\pi_\theta}[A^{\pi_t}(s,c)]$ by exact action-IS, and
$L_H(\pi_t) = L_t(\pi_t) = 0$ pointwise (the advantage has zero mean under
$\pi_t$ at every state, for any state distribution).
\emph{Step 1 (policy-shift).} The TRPO bound
\citep{schulman2015trpo,achiam2017cpo}:
$J(\pi_\theta) - J(\pi_t) \ge \frac{1}{1-\gamma} L_t(\theta)
- \frac{4\gamma A_{\max}}{(1-\gamma)^2} D_{TV}^{\max}(\pi_\theta,\pi_t)^2$,
and $D_{TV}^2 \le \mathrm{KL}_{\max}/2$ by Pinsker, giving the $C_\pi$ term.
\emph{Step 2 (staleness).} For each $a$,
$|\mathbb{E}_{s\sim d_{t-a}}[h(s)] - \mathbb{E}_{s\sim d_t}[h(s)]|
\le \|h\|_\infty \|d_{t-a} - d_t\|_1$ with
$h(s) = \mathbb{E}_{c\sim\pi_\theta}[A^{\pi_t}(s,c)]$, $\|h\|_\infty \le A_{\max}$;
Fact~1 and the telescoped drift give
$\|d_{t-a} - d_t\|_1 \le \frac{2\gamma}{1-\gamma}\, a\sqrt{\delta/2}$, hence
$|L_H(\theta) - L_t(\theta)| \le \frac{2\gamma A_{\max}}{1-\gamma}
\sum_a q_a\, a \sqrt{\delta/2}$; dividing by $(1-\gamma)$ gives the $C_s$
term.
\emph{Step 3 (estimation gaps).} Replacing $A^{\pi_t}$ by the estimate
$\hat A$ changes $L_H$ by at most
$\bar w \sum_a q_a \mathbb{E}|\hat A - A^{\pi_t}|$; replacing $\rho_\theta$ by
its clip changes it by at most
$A_{\max}\mathbb{E}|\rho_\theta - \mathrm{clip}(\rho_\theta)|$
(Lemma~\ref{ext:lem:clip} argument at the surrogate level). Chaining
Steps 1--3 yields the display.
\end{proof}

\begin{proof}[Proof of Corollary~\ref{ext:cor:tr}]
Immediate from Lemma~\ref{ext:lem:bias} and Proposition~\ref{ext:prop:bv} with
$\delta \le \delta_0$. The corollary is purely conditional on the drift
event at the nominal level $\delta_0$; no relation between $\delta_0$ and
the implemented statistic's threshold $\tau$ is asserted
(Assumption~\ref{ext:as:drift}, gaps (0)--(3)). When the measured
statistic satisfies $\delta_{\text{nat}} < \tau$ the constraint never binds,
so the unconstrained estimator (and its full replay benefit) is recovered.
\end{proof}

\begin{remark}[Scope]
The analysis is estimator-level and conditional on the policy sequence: it
does not model the optimization feedback loop (how using $\hat g_H$ changes
future drift). Empirically that loop is exactly what the trust region
stabilizes (Fig.~\ref{ext:fig:curve} vs.\ the D3IL negative controls), and the
measured per-age off-policyness and advantage-agreement spectra follow the
assumed linear-in-age growth.
\end{remark}

\section{Extended Theory: The Gaussian Chain Toolbox}
\label{ext:app:ext}

This section exploits the specific structure of the fine-tuned denoising
chain to sharpen the generic bounds of the main text: $K$ steps of Gaussian
kernels
$z_{k-1} \sim \mathcal N(\mu_\theta(z_k, s, k), \sigma_k^2 I)$ with a
\emph{fixed, shared} variance schedule (in our runs the density-model standard
deviation is the DDPM schedule floored at a fixed constant, identical across
policies and iterations; frozen steps are shared by all policies).
Throughout, $D_k(z_k, s) :=
\|\mu_{\pi_t}(z_k,s,k) - \mu_{\pi_{t-a}}(z_k,s,k)\| / \sigma_k$ denotes the
normalized per-step mean drift.

\begin{assumption}[Per-step drift constants]
\label{ext:as:perstep}
For each fine-tuned step $k$, let
$\hat\delta_k := \max_{j} \sup_{s, z_k}
\mathrm{KL}\big(\pi_{j+1}(\cdot|z_k,s,k)\,\|\,\pi_j(\cdot|z_k,s,k)\big)$
over the replay window, and $\hat\delta := \sum_k \hat\delta_k$. Note
$\delta \le \hat\delta$ (chain KL is the sum of expected per-step KLs,
Lemma~\ref{ext:lem:chainkl}, and expectations are below suprema).
\end{assumption}

\begin{remark}[On the supremum, and a high-probability weakening]
A supremum over all conditioning points cannot be verified for a neural
$\mu_\theta$; measured tail quantiles cover only the visited distribution.
All results below that use Assumption~\ref{ext:as:perstep} hold unchanged
under the weakening ``per-step KL $\le \hat\delta_k$ at visited points with
probability $\ge 1-q$ under the buffer occupancy, jointly over the window,''
at the cost of an additive term $\bar w_{\mathrm{clamp}}^2\, q_{\mathrm{tot}}$
(with $\bar w_{\mathrm{clamp}}$ the hard log-probability clamp and
$q_{\mathrm{tot}}$ the joint failure mass) in the second-moment bounds;
the clamp, not the supremum, is what caps the bad event. The per-age tail
quantiles of Table~\ref{ext:tab:diag} are estimates of the $(1{-}q)$-quantile
constants in this sense.
\end{remark}

\paragraph{Age accounting for Table~\ref{ext:tab:diag}.}
The robomimic/gym/Kitchen probes log the diagnostic on the first training
iteration after an eval-only iteration (val\_freq $=4$), so \emph{calendar}
ages there were $0,2,3,4$; the eval iteration performs no policy update, so
these correspond to $1$--$3$ \emph{updates} of staleness, consistent with
the $H{=}4$ buffer (max staleness $H{-}1{=}3$). D3IL trains every iteration,
so its calendar and update ages coincide.

\begin{table*}[t]
\centering
\small
\setlength{\tabcolsep}{4pt}
\begin{tabular}{llcccccccc}
\toprule
Domain & age & $\mathbb{E}|\log \tilde w|$ & $p_{99}|\log \tilde w|$ &
corr$(A_{\mathrm{b}}, A_{\mathrm{rb}})$ & sign-agree &
$\mathbb{E}[\tilde w^2]$ & $\mathbb{E}[w^2]$ &
$\mathbb{E}|\tilde w{-}\mathrm{clip}|$ & $|V_{\mathrm{now}}{-}V_{\mathrm{b}}|$ \\
\midrule
\multirow{3}{*}{\textsc{transport} ($M{=}112$)}
 & 1 & 0.0051 & 0.031 & 0.87 & 0.74 & 0.997 & 5.8  & $3{\times}10^{-5}$ & 0.39 \\
 & 2 & 0.0059 & 0.034 & 0.75 & 0.70 & 0.996 & 4.8  & $1{\times}10^{-5}$ & 0.43 \\
 & 3 & 0.0075 & 0.045 & 0.68 & 0.60 & 0.993 & 24.1$^{\dagger}$ & $4{\times}10^{-5}$ & 0.45 \\
\midrule
\multirow{3}{*}{D3IL \textsc{avoid} ($M{=}8$)}
 & 1 & 0.0196 & 0.112 & 0.93 & 0.88 & 0.998 & 1.11 & $7{\times}10^{-4}$ & 0.32 \\
 & 2 & 0.0334 & 0.183 & 0.85 & 0.73 & 0.988 & 1.22 & $2.7{\times}10^{-3}$ & 0.52 \\
 & 3 & 0.0474 & 0.231 & 0.75 & 0.58 & 0.979 & 1.33 & $6.2{\times}10^{-3}$ & 0.78 \\
\midrule
\multirow{3}{*}{\textsc{hopper} ($M{=}12$)}
 & 1 & 0.0025 & 0.010 & 0.99 & 0.93 & 1.000 & --- & $0$ & 0.03 \\
 & 2 & 0.0035 & 0.014 & 0.95 & 0.88 & 1.000 & --- & $0$ & 0.06 \\
 & 3 & 0.0044 & 0.018 & 0.87 & 0.81 & 1.000 & --- & $0$ & 0.09 \\
\midrule
\multirow{3}{*}{Kitchen (\textsc{complete}, $M{=}36$)}
 & 1 & 0.0059 & 0.047 & 0.82 & 0.87 & 0.997 & --- & $4.7{\times}10^{-4}$ & 0.57 \\
 & 2 & 0.0076 & 0.061 & 0.66 & 0.83 & 0.996 & --- & $4.5{\times}10^{-4}$ & 0.49 \\
 & 3 & 0.0083 & 0.050 & 0.75 & 0.79 & 0.995 & --- & $3.7{\times}10^{-4}$ & 0.51 \\
\bottomrule
\end{tabular}
\caption{\textbf{Per-age replay diagnostics across four domains} (age =
\emph{policy updates} since collection, with calendar-age accounting in
the \emph{Age accounting} note of this appendix; single-seed instrumented
probes, each cell pooling all logged minibatch diagnostics at iterations
$\ge 6$; CHORD $H{=}4$, $\tau{=}0.003$ probes;
$A_{\mathrm{b}}$/$A_{\mathrm{rb}}$ = birth-time / re-baselined advantage).
$\tilde w$ is the implemented dimension-normalized ratio; the summed
true-ratio second moment $\mathbb{E}[w^2]$ (Remark~\ref{ext:rem:meanratio}) is
reported where logged. Note its magnitude on \textsc{transport}
($M{=}112$): the geometric-mean form the update actually applies is what
keeps the measured importance-weighting second moment $\le 1.014$. Note
also $\mathbb{E}[\tilde w] \ne 1$ (Lemma~\ref{ext:lem:temper}), so this second
moment alone does not bound the normalized IS variance; the direct
evidence is the measured per-age gradient variance
(Fig.~\ref{ext:fig:biasvar}b). $^{\dagger}$mean over the two logged diagnostics
($6.2$ and $42.0$; max $42$), a fragile cell we report for transparency.
Drift ($\mathbb{E}|\log\tilde w|$) is linear in age in every domain with
task-dependent slope; birth-vs-re-baselined credit agreement (corr,
sign-agree) decays with age; the last column is the mean clipping
distortion $\mathbb{E}|\tilde w - \mathrm{clip}(\tilde w)|$ (not a clip
probability), which stays negligible in the low-drift domains.}
\label{ext:tab:diag}
\end{table*}

\begin{lemma}[Exact chain-KL decomposition]
\label{ext:lem:chainkl}
For chain distributions $\pi_\theta(c|s), \pi_{\theta'}(c|s)$ with the same
initial law and the same fixed variance schedule,
\[
\mathrm{KL}\big(\pi_\theta(c|s)\,\|\,\pi_{\theta'}(c|s)\big)
= \sum_{k} \mathbb{E}_{z_k \sim p_\theta(\cdot|s)}
\left[\frac{\|\mu_\theta - \mu_{\theta'}\|^2}{2\sigma_k^2}\right],
\]
with frozen steps contributing zero. Moreover: (a) each \emph{per-step
conditional} KL is symmetric in $(\theta,\theta')$ (the chain-level KL is
not: the weighting marginals differ); (b) for chains sampled from
$\pi_{\theta}$, the expected summed per-step log-ratios equal
$\mathrm{KL}(\pi_\theta \| \pi_{\theta'})$ exactly; in particular, summed
log-ratios of \emph{stored} (behavior-sampled) chains estimate
$\mathrm{KL}(\pi_{\mathrm{beh}} \| \pi_t)$, which matches the forward
direction to $O(\hat\delta^{3/2})$; (c) every marginal obeys
$\mathrm{TV}(p_\theta(z_k|s), p_{\theta'}(z_k|s)) \le
\sqrt{\mathrm{KL}(\pi_\theta(c|s)\|\pi_{\theta'}(c|s))/2}$.
\end{lemma}

\begin{proof}
Chain rule of KL for the Markov joint: the initial terms cancel (same law);
each conditional term is the equal-covariance Gaussian KL
$\|\Delta\mu\|^2/(2\sigma_k^2)$, which is symmetric, giving (a). (b) is
the definition of KL applied to the product density; the direction gap is
bounded by $\sum_k \sup (D_k^2/2)$ times the marginal TV, which is
$O(\hat\delta \cdot \sqrt{\hat\delta})$ by (c). (c) is data processing
($z_k$ is a pushforward of the chain) followed by Pinsker.
\end{proof}

\begin{remark}[The implemented ratio is a geometric mean]
\label{ext:rem:meanratio}
The implementation averages per-coordinate log-probabilities over the
executed chunk and action dimensions ($M = h_{\mathrm{exec}} \times D_a$
coordinates; $M = 112$ on \textsc{transport}, $8$ on D3IL), so the ratio it
clips and the KL it monitors live on the scale $\log \tilde w = \frac1M \log
w$. Consequences, exact under Lemma~\ref{ext:lem:lograt}(a): the monitored $k_1$
statistic estimates $\mathrm{KL}/M$ and the $k_3$ statistic
$\approx \mathrm{KL}/M^2$; and $\mathbb{E}[\tilde w^2] = \exp\big(D^2
(2-M)/M^2\big) \le 1$ for $M \ge 2$, so dimension-normalized second moments
are \emph{compressive} and must be converted before being read as
effective-sample-size statements about the true ratio $w$. Two facts are
scale-invariant and unaffected: the \emph{linearity in age} of mean
log-ratios (a linear functional), and all regime \emph{comparisons} made on a
common scale (e.g., the trust region's adaptive budget, Fig.~\ref{ext:fig:passes}).
Conversely, the drift that enters the outer-MDP bounds (Facts~1--2) is the
executed-chunk marginal's TV, which by Lemma~\ref{ext:lem:chainkl}(c) is
controlled by the chain KL; the summed scale is an over-estimate of the
decision-relevant drift and should not be read as a warning sign.
\end{remark}

\begin{lemma}[Gaussian log-ratio law]
\label{ext:lem:lograt}
Fix $(s, z_k)$ and let $z_{k-1} \sim \pi_{t-a}(\cdot|z_k,s)$. Then:
(a) $\log w_k \sim \mathcal N(-D_k^2/2,\; D_k^2)$ exactly, and the per-step
conditional KL (either direction) is $D_k^2/2$;
(b) under Assumption~\ref{ext:as:perstep}, pointwise
$D_k(\pi_{t-a} \to \pi_t) \le a\sqrt{2\hat\delta_k}$ (triangle inequality on
mean functions at the same conditioning point: $\sqrt{\mathrm{KL}}$
telescopes for fixed-variance Gaussians without invoking Pinsker);
(c) $\mathbb{E}_{c \sim \pi_{t-a}}[w^2] \le \exp\big(\sum_k \sup_{z_k}
D_k^2\big) \le e^{2 a^2 \hat\delta}$, hence
$\mathrm{ESS}_a \ge N e^{-2a^2\hat\delta}$ and the IS contribution to
$\sigma_a^2$ is bounded by $e^{2a^2\hat\delta} \cdot \sigma_{0,\sup}^2$;
(d) $\mathbb{E}|\log w| \le a^2 \hat\delta + \sqrt{2/\pi}\, a \sum_k
\sqrt{2\hat\delta_k}$, linear in age to leading order, while
$\mathbb{E}[w^2] - 1 = O(a^2 \hat\delta)$ is quadratic in age.
\end{lemma}

\begin{proof}
(a) At $x = \mu_2 + \sigma\varepsilon$,
$\log \frac{\mathcal N(x;\mu_1,\sigma^2 I)}{\mathcal N(x;\mu_2,\sigma^2 I)} =
-\frac{\|\Delta\mu\|^2}{2\sigma^2} - \frac{\langle\Delta\mu,
\varepsilon\rangle}{\sigma}$, Gaussian with the stated moments; the mean is
forced by $\mathbb{E}[w]=1$. (b) $\|\mu_{\pi_t} - \mu_{\pi_{t-a}}\| \le
\sum_{j} \|\mu_{j+1} - \mu_j\|$ at the same $(z_k, s)$, and each summand is
$\sigma_k\sqrt{2\,\mathrm{KL}_{j,k}} \le \sigma_k \sqrt{2\hat\delta_k}$ by
(a). (c) $\mathbb{E}[w_k^2 \mid z_k] = e^{D_k^2}$ (log-normal second moment
with the pinned mean); the later factors are measurable w.r.t.\ the earlier
steps, so peeling innermost-out and bounding each conditional factor by its
supremum gives the product bound; insert (b). (d)
$\mathbb{E}|\mathcal N(m,v)| \le |m| + \sqrt{2v/\pi}$ per step and sum;
for the second claim expand $e^{2a^2\hat\delta} - 1$.
\end{proof}

\begin{lemma}[Two moments of the dimension-normalized ratio]
\label{ext:lem:temper}
Fix $(s,z_k)$, let $z_{k-1}\sim\pi_{t-a}(\cdot|z_k,s)$, $\tilde w_k = w_k^{1/M}$,
$D_k$ as in Lemma~\ref{ext:lem:lograt}, $\Delta_k := \mu_{\pi_t}-\mu_{\pi_{t-a}}$,
$J_k := \partial_\theta\mu_{\pi_t}$. Exactly:
(a) $\mathbb{E}[\tilde w_k \mid z_k] = \exp\big({-\tfrac{(M-1)D_k^2}{2M^2}}\big)$,
hence $0 \le 1-\mathbb{E}[\tilde w_k\mid z_k] \le \tfrac{(M-1)D_k^2}{2M^2}
\le a^2\hat\delta_k/M$: the mean-ratio identity fails only at \emph{second}
order in drift, with a $G$-free constant, so a baseline $b(s)$ leaks into the
implemented \emph{surrogate value} by at most $|b(s)|\,a^2\hat\delta_k/M$.
(b) $\mathbb{E}[\tilde w_k\,\nabla_\theta\log\pi_t \mid z_k]
= -(1-\tfrac1M)\,\mathbb{E}[\tilde w_k\mid z_k]\,J_k^\top\Delta_k/\sigma_k^2$,
so the baseline term of the implemented \emph{gradient}
($\nabla_\theta\tilde w = \tilde w\,\nabla_\theta\log\pi_\theta/M$) does not
cancel; its norm is at most
$|b(s)|\,\tfrac{M-1}{M^2}\,G_{\mathrm{in}}\,a\sqrt{2\hat\delta_k}$:
first order in $a\sqrt{\hat\delta}$, the currency of Lemma~\ref{ext:lem:bias}.
\end{lemma}

\begin{remark}[What this lemma does and does not establish]
\label{ext:rem:temperscope}
The lemma bounds two moments; it is \emph{not} an implementation bridge.
(i) The tilting in part (b) shows the normalized ratio corrects only a
$1/M$ fraction of the action-distribution shift ($q\,\tilde w$ has mean
$\mu_{\mathrm{beh}} + \Delta_k/M$, versus the exact-IS target
$\mu_{\mathrm{beh}} + \Delta_k$): for general advantage-dependent
integrands the gap to exact IS is first order,
$\approx (1{-}\tfrac1M)\|\Delta_k\|/\sigma_k$, with \emph{no} $M$
suppression: for large $M$, $\tilde w \to 1$ and the implemented update
performs almost no distributional correction, relying instead on the trust
region and small measured drift. (ii) The absolute $1/M$ factor in the
leakage bound is matched by the $1/M$ scaling of the implemented gradient
signal ($\nabla_\theta \tilde w = \tilde w \nabla_\theta\log\pi_\theta/M$),
so the \emph{relative} distortion is not $M$-suppressed. (iii) The lemma
treats the unclamped ratio; the implementation clamps
log-probabilities. (iv) The age-$0$ coincidence with DPPO holds at the
first evaluation of each iteration; within-iteration PPO passes move
$\theta$ off $\pi_{\mathrm{beh}}$ at every age, identically for CHORD and
DPPO.
\end{remark}

\begin{proof}
(a) By Lemma~\ref{ext:lem:lograt}(a), $\log\tilde w_k\mid z_k \sim
\mathcal N(-D_k^2/(2M),\,D_k^2/M^2)$; the log-normal mean gives the display;
$1-x \le e^{-x} \le 1$ and $D_k^2 \le 2a^2\hat\delta_k$
(Lemma~\ref{ext:lem:lograt}(b)) give the bracket.
(b) $\log w_k$ is linear in $z_{k-1}$, so $\tilde w_k \propto
\exp(\langle\Delta_k, z_{k-1}\rangle/(M\sigma_k^2))$; exponential tilting of
$\mathcal N(\mu',\sigma_k^2 I)$ shifts its mean by $\Delta_k/M$, so
$\mathbb{E}[\tilde w_k f(z_{k-1})] = \mathbb{E}[\tilde w_k]\,
\mathbb{E}_{z\sim\mathcal N(\mu'+\Delta_k/M,\,\sigma_k^2 I)}[f(z)]$. The score
of $\pi_t$ is linear in $z_{k-1}$ and evaluates at the tilted mean to
$-(1-\tfrac1M)J_k^\top\Delta_k/\sigma_k^2$. For the norm, write
$J_k^\top\Delta_k/\sigma_k^2 = D_k\cdot J_k^\top\hat u/\sigma_k$ with
$\hat u = \Delta_k/\|\Delta_k\|$; $J_k^\top\hat u/\sigma_k$ is the score at
the one-$\sigma$ point $\mu_{\pi_t}+\sigma_k\hat u$, bounded by
$G_{\mathrm{in}}$; insert Lemma~\ref{ext:lem:lograt}(b),
$\mathbb{E}[\tilde w_k]\le 1$, and the $1/M$ prefactor of
$\nabla_\theta\tilde w$.
\end{proof}

\begin{corollary}[Bias is first-order in drift; IS variance is second-order]
\label{ext:cor:asym}
In the common currency $\hat\delta$: the staleness bias of an age-$a$ slice
is at most $\kappa\, a \sqrt{\hat\delta/2}$ (Lemma~\ref{ext:lem:bias} with
$\delta \le \hat\delta$), which is first-order in $a\sqrt{\hat\delta}$, while
the importance-weighting variance inflation is $e^{2a^2\hat\delta} - 1 =
O(a^2 \hat\delta)$, which is second-order. Within the IS channel (the only
variance channel this bounds; state-distribution and target-staleness
contributions to $\sigma_a$ are measured, not bounded, as in
Proposition~\ref{ext:prop:bv}), replay degrades through bias before it degrades
through variance, in the small-drift asymptotic where these bounds are
informative (empirically consistent in all measured regimes). The
exponential bound is sharp only
for small $a^2\hat\delta$; at large drift the hard clamps take over.
\end{corollary}

\begin{lemma}[Per-step subsampling; occupancy shift without the $K$ factor]
\label{ext:lem:substep}
(a) Sampling denoising indices uniformly gives an unbiased (up to the fixed
$1/K$, resp.\ mean-over-pairs, normalization shared with on-policy DPPO)
estimator of the all-steps objective: subsampling adds variance, never
bias. (b) Let $g^{\mathrm{inner}}_t$ be the current inner-MDP gradient (the
DPPO objective at age $0$) and $G_{\mathrm{in}}$ the per-step score bound.
Under Assumptions~\ref{ext:as:drift}, \ref{ext:as:reg}, \ref{ext:as:perstep}, the
exact-IS per-step replay estimator obeys
\[
\big\|\mathbb{E}[\hat g^{\mathrm{sub}}_{t,a}] - g^{\mathrm{inner}}_t\big\|
\;\le\; \kappa\, a \sqrt{\delta/2}
\;+\; G_{\mathrm{in}} A_{\max}\; a\sqrt{\hat\delta/2},
\]
i.e., the inner-occupancy term carries \emph{no} factor of $K$.
\end{lemma}

\begin{proof}
(a) Linearity of expectation over the uniform index. (b) Exact per-step IS
corrects the sampled action at step $k$; the residual is the occupancy
mismatch, split as $\|d_{t-a} - d_t\|_{TV}$ (inside $\kappa$, Fact~1) plus
$\mathbb{E}_s\,\mathrm{TV}(p_{t-a}(z_k|s), p_t(z_k|s))$. By
Lemma~\ref{ext:lem:chainkl}(c) the latter is at most
$\sqrt{\mathrm{KL}_{\mathrm{chain}}/2}$, and by Lemma~\ref{ext:lem:lograt}(b)
$\mathrm{KL}_{\mathrm{chain}} = \sum_k \mathbb{E}[D_k^2/2] \le a^2
\hat\delta$; hence the shift is $\le a\sqrt{\hat\delta/2}$ uniformly in $k$.
TV sub-additivity across steps would cost a factor $K$; one application of
Pinsker at the chain level costs only the square root of the summed KLs.
\end{proof}

\begin{proposition}[Optimal age weights: water-filling]
\label{ext:prop:weights}
Let $\hat g_q = \sum_{a=0}^{H-1} q_a \hat g_{t,a}$ with $q$ on the simplex,
slices independent given the policy sequence, $\sigma_a \approx \sigma$, and
$v := \sigma^2/N$, $\beta := \kappa^2\delta/2$ (so that uniform weights
recover Proposition~\ref{ext:prop:bv} exactly:
$\beta(\sum_a a/H)^2 = \frac{\kappa^2\delta}{8}(H-1)^2$). Then
\[
\mathrm{MSE}(\hat g_q) \le F(q) := v \sum_a q_a^2 + \beta \Big(\sum_a q_a
a\Big)^2,
\]
$F$ is strictly convex with the unique water-filling minimizer
$q_a^\star = \big(\nu - 2\beta \bar a^\star a\big)_+ / (2v)$, a linearly
decreasing ramp truncated at a cutoff age; in the continuum limit the cutoff
is $a^\star = (12\sigma^2 / (N\kappa^2\delta))^{1/3} = 3^{1/3} H^\star$ with
$q^\star(a) \propto (a^\star - a)_+$.
\emph{(A)} As $\delta \to 0$ at fixed window, $q^\star \to$ uniform: $\lambda
= 1$ is bound-optimal exactly in the low-drift regime where replay wins.
\emph{(B)} (Continuum asymptotic) $\min_H F(\mathrm{uniform}_H) \big/
F(q^\star) = 3^{4/3}/4 \approx 1.082$: age-shaping improves the bound by at
most $8.2\%$ over tuned-uniform, at every $(N, \delta)$.
\emph{(C)} Along the geometric family $q_a \propto \lambda^a$ (the
$\lambda^{\mathrm{age}}$ of Eq.~\ref{ext:eq:rebaseline}): $F'(1) = 2\beta \bar a\,
\mathrm{Var}(a) > 0$, so $\lambda^\star < 1$ strictly for $\delta > 0$,
$\lambda^\star \to 1$ as $\delta \to 0$, and the excess of $\lambda = 1$ is
$O(\delta^2)$, i.e., second-order, while the choice of $H$ is first-order:
\emph{tune $H$, leave $\lambda = 1$}.
This parallels the sample-reuse programs of GePPO
\citep{queeney2021geppo}; the objective here is the gradient MSE under the
drift model (bias enters squared through a rank-one term), yielding the
closed-form cutoff tied to the cubic law and the no-shaping conclusion
(A)--(C), where GePPO's penalty-plus-ESS program yields reuse weights it
recommends deploying.
\end{proposition}

\begin{proof}
Bias by linearity and the triangle inequality over slices
(Lemma~\ref{ext:lem:bias}); variance by independence. $\nabla^2 F = 2vI + 2\beta
a a^\top \succ 0$. KKT on the simplex: $2vq_a + 2\beta\bar a a = \nu -
\mu_a$; complementary slackness gives the ramp with prefix support.
Continuum: normalizing $q(a) = c(a^\star - a)_+$ gives $c = 2/a^{\star 2}$,
$\bar a = a^\star/3$; the boundary condition $q(a^\star) = 0$ with
stationarity yields $a^{\star 3} = 6v/\beta = 3 H^{\star 3}$. (B): $F(\mathrm{
uniform}_H) = v/H + \beta H^2/4$, minimized at $H^{\star3} = 2v/\beta$ with
value $\tfrac32 v/H^\star$; $F(q^\star) = 2v/a^\star = 2 \cdot 3^{-1/3}
v/H^\star$. (C): $\dot q_a|_{\lambda=1} = (a - \bar a)/H$, so
$\frac{d}{d\lambda}\sum q_a^2 = 0$ and $\frac{d}{d\lambda}\sum q_a a =
\mathrm{Var}(a) = (H^2-1)/12$; strict convexity converts $F'(1) = O(\delta)$
into an $O(\delta^2)$ excess at the geometric-family optimum.
\end{proof}

\begin{corollary}[A sufficient condition for re-baselining gain]
\label{ext:cor:rebasegain}
Fix an age slice and suppose $\rho(s) \in [\rho_{\min}, \rho_{\max}]$ with
$\rho_{\min} > 0$ (an explicit assumption: $w > 0$ alone does not give a
uniform lower bound, since the score norm can vanish).
With $\Delta_V := V_{\phi,\mathrm{now}} - V_{\mathrm{birth}}$ and
$\varepsilon_2 := \|V_{\phi,\mathrm{now}} - b^\star\|_{L^2(d')}$,
\begin{multline*}
\mathrm{Var}(V_{\mathrm{birth}}) - \mathrm{Var}(V_{\phi,\mathrm{now}})
\;\ge\;\\ \tfrac1N\Big(\rho_{\min}\, \mathbb{E}[\Delta_V^2] - 2\rho_{\max}\,
\varepsilon_2 \sqrt{\mathbb{E}[\Delta_V^2]}\Big),
\end{multline*}
strictly positive whenever the measured critic drift exceeds the
critic-suboptimality threshold, $\sqrt{\mathbb{E}[\Delta_V^2]} >
2(\rho_{\max}/\rho_{\min})\varepsilon_2$. We do not estimate $b^\star$,
$\varepsilon_2$, or $\rho_{\min/\max}$ in our runs, so whether the
threshold holds is not verified; the $V$-drift panel of
Fig.~\ref{ext:fig:agespectrum} measures only $\Delta_V$, and the design choice
is supported empirically by the ablation (Table~\ref{ext:tab:ablation}).
\end{corollary}

\begin{proof}
From Proposition~\ref{ext:prop:baseline},
$\mathrm{Var}(b) - \mathrm{Var}(b^\star) = \frac1N \mathbb{E}[\rho\,(b -
b^\star)^2]$. Subtract the two instances and expand $(V_b - b^\star)^2 -
(V_n - b^\star)^2 = \Delta_V^2 - 2\Delta_V (V_n - b^\star)$; bound the square
term below with $\rho_{\min}$ and the cross term with Cauchy--Schwarz and
$\rho_{\max}$.
\end{proof}

\begin{lemma}[Behavior-centered clipping implies approximate
current-centered clipping]
\label{ext:lem:clipcenter}
Let $w = \pi_t/\pi_{\mathrm{beh}}$ at an age-$a$ data point and let $r =
\pi_\theta/\pi_{\mathrm{beh}}$ be the implemented (behavior-centered) ratio,
clipped to $[1-\epsilon, 1+\epsilon]$. Writing $r_t = \pi_\theta/\pi_t = r
\cdot u$ with $u = 1/w$: on the event $|w - 1| \le \tfrac12$, the
behavior-centered clip range is contained in a current-centered clip of
radius $\epsilon + 2|w-1|(1+\epsilon)$. Moreover: (i) by
Lemma~\ref{ext:lem:lograt}(a)--(b), with probability $\ge 1-q$ over the sampled
point, $|w - 1| = O\big(a\sqrt{\hat\delta_k \ln(1/q)}\big)$; (ii)
distribution-free, $\mathbb{P}(|w - 1| \ge x) \le 3\,\bar{\mathcal K}_a /
x^2$ for $x \le \tfrac12$, where $\bar{\mathcal K}_a$ is the measured
occupancy-averaged age-$a$ KL, using $h(1 \pm x) \ge x^2/3$ on $[0,
\tfrac12]$ and Markov. Hence CHORD's fixed-radius behavior-centered clip is,
per sample with high probability, a current-centered clip whose radius
degrades \emph{linearly in age}, on the same scale as
Lemma~\ref{ext:lem:bias}; this quantifies the concern that stale proximal centers
degrade PPO \citep{queeney2021geppo}.
\end{lemma}

\begin{proof}
Containment: $|r_t - 1| \le u|r - 1| + |u - 1| \le \epsilon + |u-1|(1 +
\epsilon)$ and $|u - 1| = |w-1|/w \le 2|w-1|$ for $|w-1| \le \tfrac12$.
(i) Gaussian tail on $\log w$, exponentiate. (ii) $h(w) = (w-1) - \log w$ is
decreasing on $(0,1)$, increasing on $(1,\infty)$;
$h(1+x) \ge \frac{x^2}{2} - \frac{x^3}{3} \ge \frac{x^2}{3}$ and $h(1-x) \ge
\frac{x^2}{2}$ on $[0,\tfrac12]$; Markov on $h$.
\end{proof}

\begin{proposition}[Tightness]
\label{ext:prop:tight}
(a) If $\gamma = 0$ (contextual bandit), the exact-IS replay estimator
\eqref{ext:eq:est} is exactly unbiased at every age: both channels of
Lemma~\ref{ext:lem:bias} require $\gamma > 0$, so staleness cost is an MDP
phenomenon; the chain itself replays for free. (b) The linear-in-age rate is
attained: let $s_0$ have actions $u$ (terminate, reward $1$) and $d$
(self-loop, reward $0$) with $\pi_j = \mathrm{Bern}(p_j)$ drifting at
$\mathrm{KL} = \delta$ per iteration. Then $V^{\pi}(s_0) =
p/(1-\gamma(1-p))$, $d^\pi(s_0) = (1-\gamma)/(1-\gamma(1-p))$, and the
exact-IS stale expectation collapses to $g(p_{t-a})$ with $g(p) =
(1-\gamma)^2/(1-\gamma(1-p))^2$; since $|g'| \ge 2\gamma(1-\gamma)^2 > 0$ and
$g$ is strictly monotone, the two bias channels reinforce and
$\|\mathbb{E}[\hat g_{t,a}] - g_t\| = \Theta(a\sqrt\delta)$ for $a \le
a_0(\delta)$.
\end{proposition}

\begin{proof}
(a) With $d' = d = \rho_0$ and $Q^{\pi'} = Q^\pi$ (both policy-independent at
$\gamma = 0$), both channels in the proof of Lemma~\ref{ext:lem:bias} vanish.
(b) Direct computation: the Bernoulli score gives
$\mathbb{E}_{a\sim\pi}[\nabla\log\pi\, Q^{\pi'}] = Q^{\pi'}(u) - Q^{\pi'}(d)
= 1 - \gamma V^{\pi'}$; multiplying by the stale visitation $d^{\pi'}(s_0)$
gives $g(p')$; Bernoulli drift at KL $= \delta$ has $|p_{j+1} - p_j| =
\Theta(\sqrt\delta)$ for $p$ bounded away from $\{0,1\}$; the mean value
theorem on the monotone $g$ gives the rate.
\end{proof}

\begin{proposition}[The trust-region statistic concentrates]
\label{ext:prop:conc}
Let $\widehat{\mathrm{KL}} = \frac1m \sum_{i=1}^m h(\tilde w_i)$ be the
implemented $k_3$ statistic over a minibatch of $m$ transitions drawn without
replacement from the buffer, with $h \ge 0$ and $|\log \tilde w_i| \le B$
(hard clamps). Its estimand is $\bar{\mathcal K} = \mathbb{E}_{\mathrm{
buffer}}[h(\tilde w)]$, the occupancy-averaged, mixed-age,
dimension-normalized divergence ($\approx \mathrm{KL}/M^2$ to leading order,
Remark~\ref{ext:rem:meanratio}). Then, with $v_h$ the population variance and
$U_{\mathrm{emp}}$ the population range of $h(\tilde w)$ (both computable
from logs; Hoeffding's without-replacement reduction applies to the Bernstein
MGF),
\[
\mathbb{P}\big(|\widehat{\mathrm{KL}} - \bar{\mathcal K}| \ge \epsilon\big)
\le 2\exp\!\Big(\frac{-m\epsilon^2}{2v_h + \tfrac23 U_{\mathrm{emp}}
\epsilon}\Big),
\]
and under Lemma~\ref{ext:lem:lograt}(a), $v_h = O(a^4\hat\delta_k^2/M^4)$
(multiplicative scale). Union-bounding over the \emph{a-priori} pass grid
$P_{\max}$ (epochs $\times$ minibatches, fixed in the configuration): if
every executed pass ends with $\widehat{\mathrm{KL}} \le \tau -
\epsilon(m,\beta)$ on a fresh evaluation minibatch, then $\bar{\mathcal K}
\le \tau$ for all passes simultaneously with probability $\ge 1 -
P_{\max}\beta$. Algorithm~\ref{ext:alg:chord} implements the plain thresholded
training-minibatch statistic without the margin or the fresh evaluation
minibatch (and keeps the overshoot pass); the proposition states what the
stricter protocol would guarantee; it is not a property of the runs we report.
The remaining gaps of Assumption~\ref{ext:as:drift},
occupancy-average vs.\ supremum and the single kept overshoot pass,
are unchanged and stated there.
\end{proposition}

\begin{proof}
$h \ge 0$, bounded on the clamp range; Bernstein's inequality for bounded
variables, valid under sampling without replacement by the convex-order
reduction of Hoeffding (1963, \S6). The variance bound follows from
$\mathbb{E}[h \mid z] = D^2/(2M^2) + O(D^4)$ and $\mathrm{Var}(h) =
O(D^4/M^4)$ under the Gaussian law. The union bound is over a deterministic
grid, avoiding optional-stopping issues; evaluating the stopping statistic on
a fresh minibatch decouples it from the parameters updated within the pass.
\end{proof}

\section{Per-Seed Results and Frozen Confirmatory Protocol}
\label{ext:app:seeds}

\paragraph{Per-seed final-window success (exploratory cells).}
The two methods share seed IDs; the paired difference column is the primary
quantity. Extracted from the per-run Hydra logs with collision-checked
matching; runs whose log files were entangled by same-second launch
collisions were re-run and are excluded.

\begin{table}[h]
\centering
\small
\begin{tabular}{lccc}
\toprule
Seed & DPPO & CHORD & diff \\
\midrule
\multicolumn{4}{l}{\textsc{transport} $n{=}10$} \\
42 & 0.100 & 0.408 & $+0.308$ \\
43 & 0.117 & 0.675 & $+0.558$ \\
44 & 0.008 & 0.550 & $+0.542$ \\
45 & 0.000 & 0.475 & $+0.475$ \\
46 & 0.008 & 0.508 & $+0.500$ \\
\multicolumn{4}{l}{\quad $\Delta = +0.477 \pm 0.100$, CI$_{95}$ $[0.353, 0.600]$} \\
\midrule
\multicolumn{4}{l}{\textsc{square} $n{=}5$} \\
42 & 0.583 & 0.767 & $+0.183$ \\
43 & 0.550 & 0.683 & $+0.133$ \\
44 & 0.517 & 0.683 & $+0.167$ \\
45 & 0.417 & 0.583 & $+0.167$ \\
46 & 0.500 & 0.567 & $+0.067$ \\
\multicolumn{4}{l}{\quad $\Delta = +0.143 \pm 0.047$, CI$_{95}$ $[0.086, 0.201]$} \\
\midrule
\multicolumn{4}{l}{\textsc{square} $n{=}3$} \\
42 & 0.528 & 0.639 & $+0.111$ \\
43 & 0.361 & 0.611 & $+0.250$ \\
44 & 0.361 & 0.500 & $+0.139$ \\
45 & 0.250 & 0.556 & $+0.306$ \\
46 & 0.417 & 0.500 & $+0.083$ \\
\multicolumn{4}{l}{\quad $\Delta = +0.178 \pm 0.095$, CI$_{95}$ $[0.059, 0.296]$} \\
\bottomrule
\end{tabular}
\caption{Per-seed final-window success for the three tested cells
(mean of the last three evaluations; $\pm$ is SD with ddof $1$ of the
paired differences; CI$_{95}$ uses the $t_4$ quantile). All $15$ paired
differences are positive; one-sided exact sign test $p = 1/32$ per cell
(Holm $0.094$). These cells are \emph{exploratory}: seeds $45$--$46$ were
added after the three-seed results were known.}
\label{ext:tab:perseed}
\end{table}

\paragraph{Current frozen confirmatory protocol (v2 summary; the full
hashed protocol file and frozen analysis script accompany the
submission).}
Consolidated as a single canonical protocol (v2) before any confirmatory
run started; earlier versions (v1: five pairs, unpaired primary) are
superseded and so marked in the protocol file's changelog. \emph{Design:}
cells \textsc{transport} $n{=}10$, \textsc{square} $n{=}5$, \textsc{square}
$n{=}3$; methods DPPO vs.\ CHORD ($H{=}4$, $\tau{=}0.003$, re-baseline on,
the paper's single configuration); fresh seeds $47$--$54$ (eight per method per cell, $48$ runs; no prior run of this project used these seeds);
endpoint identical to the paper (final-window success: mean of the
evaluations at iterations $70/80/90$).
\emph{Primary test (fully defined):} one-sided exact \emph{sign test on
the count} of positive paired differences, $T = \#\{d_i > 0\}$,
$p = 2^{-n_{\mathrm{eff}}} \sum_{k \ge T} \binom{n_{\mathrm{eff}}}{k}$,
exact zeros dropped, cell inconclusive if $n_{\mathrm{eff}} < 6$; Holm
across the three cells. The statistic uses signs only
($T{=}8 \to p = 1/256$; $T{=}7 \to p = 9/256$). Paired means, SDs,
$t$-CIs, Wilcoxon signed-rank, and the magnitude sign-flip of the mean
are \emph{descriptive}; unpaired exact Mann--Whitney over all
$\binom{16}{8} = 12{,}870$ assignments ($\tfrac12$ tie credit) is a
labeled sensitivity analysis.
\emph{Three-tier success criteria per cell:} (1) statistically replicated:
sign test Holm-significant at $0.05$; (2) practically meaningful:
paired mean above the margin ($+0.10$ \textsc{transport}, $+0.05$
\textsc{square}); (3) strongly confirmed: lower $95\%$ paired-CI bound
above the margin. Headline criterion: direction replicates in all three
cells and \textsc{transport} reaches tier 1.
\emph{Power} (labeled an optimistic normal plug-in from outcome-aware
exploratory moments; not a guarantee): P($T{=}8$)
${\approx}\,1.00/0.99/0.78$ per cell; P(\textsc{transport} tier 1)
${\approx}\,1.00$.
\emph{Failure rules:} a run is valid iff its log has $9$--$12$
evaluations and an unshared output directory (the collision rule);
crashes rerun the same seed once, then the pair is dropped and reported;
no seed replacement; protocol changes are prohibited once any
confirmatory evaluation output is known. The analysis is executed by a
frozen script; its SHA-256, the protocol file's, and the extraction
matcher's are recorded in the protocol file.
\emph{Transport factorial:} a \emph{pre-specified completion analysis},
not a blind preregistration; three of four cells were partially known at
specification time. Sole inferential contrast: the replay main effect
(count-based sign test on per-seed effects across the shared seeds,
one-sided, predicted ${\approx}{+}0.45$). The trust-region main effect
and the interaction (both predicted ${\approx}\,0$) are assessed by
\emph{equivalence}: declared negligible only if the $90\%$ paired CI lies
within $\pm 0.10$, otherwise reported as unresolved.

\paragraph{Per-seed values for the remaining paired cells (3 seeds each).}
\textsc{transport} $n{=}25$: DPPO $(0.417, 0.347, 0.217)$, CHORD
$(0.553, 0.540, 0.590)$, diffs $(+0.137, +0.193, +0.373)$;
\textsc{square} $n{=}10$: DPPO $(0.625, 0.667, 0.625)$, CHORD
$(0.617, 0.692, 0.608)$, diffs $(-0.008, +0.025, -0.017)$;
\textsc{lift}: DPPO $(0.942, 0.975, 0.983)$, CHORD $(0.975, 0.992,
0.983)$, diffs $(+0.033, +0.017, 0.000)$;
\textsc{can}: DPPO $(0.950, 0.950, 0.975)$, CHORD $(0.967, 0.942,
0.967)$, diffs $(+0.017, -0.008, -0.008)$. Seeds $42/43/44$ in order;
these back the corresponding error bars of Fig.~\ref{ext:fig:gapscaling}.

\paragraph{Factorial cells and DAWR, per seed (\textsc{transport} $n{=}10$,
seeds $42$--$46$ / $42$--$44$).}
$H{=}1$/TR-on (full CHORD stack, no replay): $(0.033, 0.000, 0.150, 0.033,
0.008)$, mean $0.045$. $H{=}4$/TR-off (replay, no trust region): $(0.433,
0.675, 0.550, 0.475, 0.508)$, mean $0.528$; seed $42$ is the archival
June-29 run with identical overrides, and seeds $43$--$46$ were launched
for the completion analysis. $H{=}1$/TR-off (DPPO) and $H{=}4$/TR-on (CHORD) are
in Table~\ref{ext:tab:perseed}. Per-seed replay effects: $(+0.354, +0.617,
+0.471, +0.458, +0.500)$. DAWR (identical protocol): final-window
$(0.000, 0.000, 0.000)$ from starts of $0.15$--$0.25$.

\end{document}